\documentclass[10pt,twocolumn,letterpaper]{article}

\usepackage[pagenumbers]{cvpr}
\usepackage{marvosym}
\ifdefined\pdfglyphtounicode
    \pdfglyphtounicode{Letter}{2709}
\fi

\AtBeginDocument{%
    \crefname{figure}{Fig.}{Fig.}%
    \Crefname{figure}{Fig.}{Fig.}%
}

\usepackage{float}


\usepackage{titletoc,etoolbox}

\newcommand{\mainequationref}[2]{%
    \ifdefined\fastlvumergedappendix\eqref{#1}\else(#2)\fi
}

\newcommand{\suppcontentstitle}[1]{%
    \def\suppcontentstext{#1}%
    \patchcmd{\suppcontentstext}{\hskip -1em.~}{}{}{}%
    \suppcontentstext
}
\titlecontents{suppsection}[1.8em]
    {\addvspace{0.7em}\bfseries}
    {\contentslabel{1.8em}\suppcontentstitle}{}
    {\hfill\contentspage}
\titlecontents{suppsubsection}[3.8em]
    {}
    {\contentslabel{2.3em}\suppcontentstitle}{}
    {\titlerule*[0.6em]{.}\contentspage}

\definecolor{cvprblue}{rgb}{0.21,0.49,0.74}
\usepackage[
    pagebackref,
    breaklinks,
    colorlinks,
    allcolors=cvprblue,
    hyperfootnotes=false
]{hyperref}

\newcommand{\suppref}[1]{\ref{#1}}

\def\confName{CVPR}
\def\confYear{2027}

\title{FastLVU: Fast Long-Video Understanding via Parametric Memory Retrieval}

\author{%
Chuiyun Wu$^{1}$ \enspace
Pengfei Chen$^{2,\dagger}$ \enspace
Lingxi Xie$^{2,\ddagger}$ \enspace
Xinyue Huo$^{2}$ \enspace
Jiannan Ge$^{2}$\\
Kaiwen Duan$^{2}$ \enspace
Jincheng Yang$^{3}$ \enspace
Jiemin Fang$^{2}$ \enspace
Xinggang Wang\textsuperscript{1,\Letter} \enspace
Wenyu Liu$^{1}$ \enspace
Qi Tian\textsuperscript{2,4,\Letter}\\[0.25em]
{\small$^{1}$Huazhong University of Science and Technology \quad  \small$^{2}$Huawei Technologies Ltd.}\\
{\small$^{3}$Sun Yat-sen University \quad   $^{4}$Guangdong Laboratory of Artificial Intelligence and Digital Enonomy (SZ)} 
}

\usepackage{booktabs}
\usepackage{tabularx}
\usepackage{array}
\usepackage{makecell}
\usepackage{xcolor}
\usepackage{colortbl}

\definecolor{tblClosed}{HTML}{E8F0FE} 
\definecolor{tblOpen}{HTML}{FFF6E5}   
\definecolor{tblFrame}{HTML}{EAF7ED} 
\definecolor{tblParam}{HTML}{F0E8FA} 

\providecommand{\tblNA}{\textemdash}

\newcommand{\method}{FastLVU\xspace}

\makeatletter
\patchcmd{\@maketitle}{\vspace*{24pt}}{\vspace*{10pt}}{}%
    {\PackageError{fastlvu}{Title spacing patch failed}
    {Check the title block in cvpr.sty.}}

\patchcmd{\@maketitle}{\vskip .5em}{\vskip 2pt}{}%
    {\PackageError{fastlvu}{Author spacing patch failed}
    {Check the title block in cvpr.sty.}}

\patchcmd{\@maketitle}{\vspace*{12pt}}{\vspace*{4pt}}{}%
    {\PackageError{fastlvu}{Title footer spacing patch failed}
    {Check the title block in cvpr.sty.}}

\g@addto@macro\@maketitle{%
    \begin{minipage}{\textwidth}
        \centering
        \includegraphics[
            width=\linewidth,
            keepaspectratio
        ]{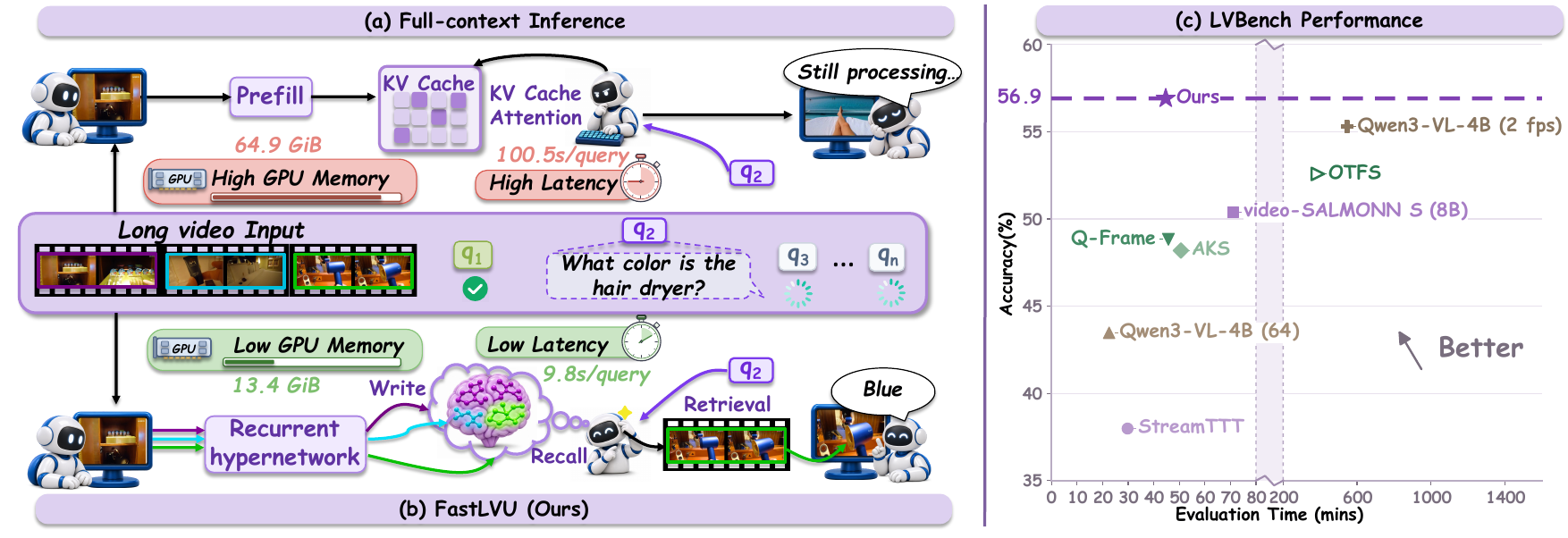}
        \captionsetup{hypcap=false}
        \vspace{-20pt}
        \captionof{figure}{%
            \textbf{Efficient long-video question answering with \method{}.}
            (a) Full-context recomputation repeats visual prefilling for each question.
            (b) \method{} reuses parametric memory to retrieve original frames for answering.
            In (a,b), peak GPU memory and amortized time per query are measured on
            five LVBench videos (76 questions), using Qwen3-VL-4B on one NVIDIA A800 (80GB).
            (c) LVBench QA accuracy vs.\ evaluation time on eight NVIDIA A800 GPUs;
            the dashed line marks \method{} accuracy.
        }
        \label{fig:motivation}
    \end{minipage}
    \par\vspace{8pt}
}
\makeatother

\begin{document}

\maketitle


\makeatletter
\begingroup
    \renewcommand{\thefootnote}{}
    \long\def\@makefntext#1{%
        \raggedright
        \setlength{\leftskip}{1em}%
        \setlength{\parindent}{0pt}%
        \noindent#1\par
    }
    \footnotetext{%
        \Letter~Corresponding author.\quad
        \ensuremath{\dagger}~Project leader.\quad
        \ensuremath{\ddagger}~Team leader.
        \par\noindent
        Emails:
        C.~Wu \& X.~Wang: {\scriptsize\texttt{\{wuchuiyun,xgwang\}@hust.edu.cn}};
        P.~Chen \& L.~Xie: {\scriptsize\texttt{\{chenpf98,198808xc\}@gmail.com}};
        Q.~Tian: {\scriptsize\texttt{tian.qi1@huawei.com}}.%
    }
\endgroup
\makeatother

\begin{abstract}
Long-video question answering requires locating sparse visual evidence, but repeatedly processing long visual contexts is costly. We present \method{}, a framework for efficient frame selection through reusable parametric memory. A recurrent hypernetwork constructs query-independent local and global memories with linear-complexity state updates. These memories are built without per-video gradient optimization and reused across questions. For each question, a parameter decoder generates chunk-specific LoRA updates, enabling a frozen vision-language backbone to rank video segments by question likelihood with text-only inputs. The frozen base model then answers from 64 retrieved original frames, retaining access to fine-grained visual evidence. We evaluate \method{} across three backbones and four benchmarks. With Qwen3-VL-4B, it achieves state-of-the-art QA accuracy among the compared frame-selection methods on all four benchmarks, including 56.9\% on LVBench. On a single A800 with 76 questions from five LVBench videos, \method{} reduces amortized per-query time from 100.5 to 9.8 seconds, a $10.3\times$ speedup, and peak GPU memory from 64.9 to 13.4\,GiB relative to full-context recomputation. The same memories also support video-level filtering for question answering over a video library.
\end{abstract}

\vspace{-10pt}
\section{Introduction}
\label{sec:intro}

Long videos contain events and visual details distributed across extended periods of time. Users may ask multiple questions about the same lecture, instructional recording, or movie, each requiring different visual evidence. Vision-language models (VLMs)~\cite{bai2025qwen25vl,zhang2025llavavideovideoinstructiontuning,team2025kwai} typically encode sampled frames into visual tokens. Processing more frames increases visual encoding and attention costs, as well as KV-cache memory usage. Long visual sequences can also lead to attention distraction~\cite{tworkowski2023focused,liu2024lost} or exceed the model’s context window. Repeatedly processing the same video for different questions further increases these costs. Efficient long-video understanding therefore requires a reusable video representation and a compact visual context for each question.

One promising direction is \textbf{parametric video memory}, which encodes video information into updates to a pretrained model's parameters. By storing video information in parameters, this approach can reduce or even eliminate the need for visual tokens in the context at query time. Video-conditioned parameter updates specialize a pretrained model to a particular video, making its content available for subsequent questions. 
Test-time training (TTT)~\cite{feng2026place,sun2024learning} accumulates input information in online-updated fast weights, while context-internalization methods learn or generate input-specific adapters. Both relate to the broader goal of retaining useful adaptations from experience in recursive self-improvement (RSI)~\cite{tan2026metarsi,zweiger2026self}. For video understanding, these mechanisms motivate reusable, query-independent video memories.
\begin{figure*}[t]
    \centering
    \includegraphics[
        width=\textwidth,
        keepaspectratio
    ]{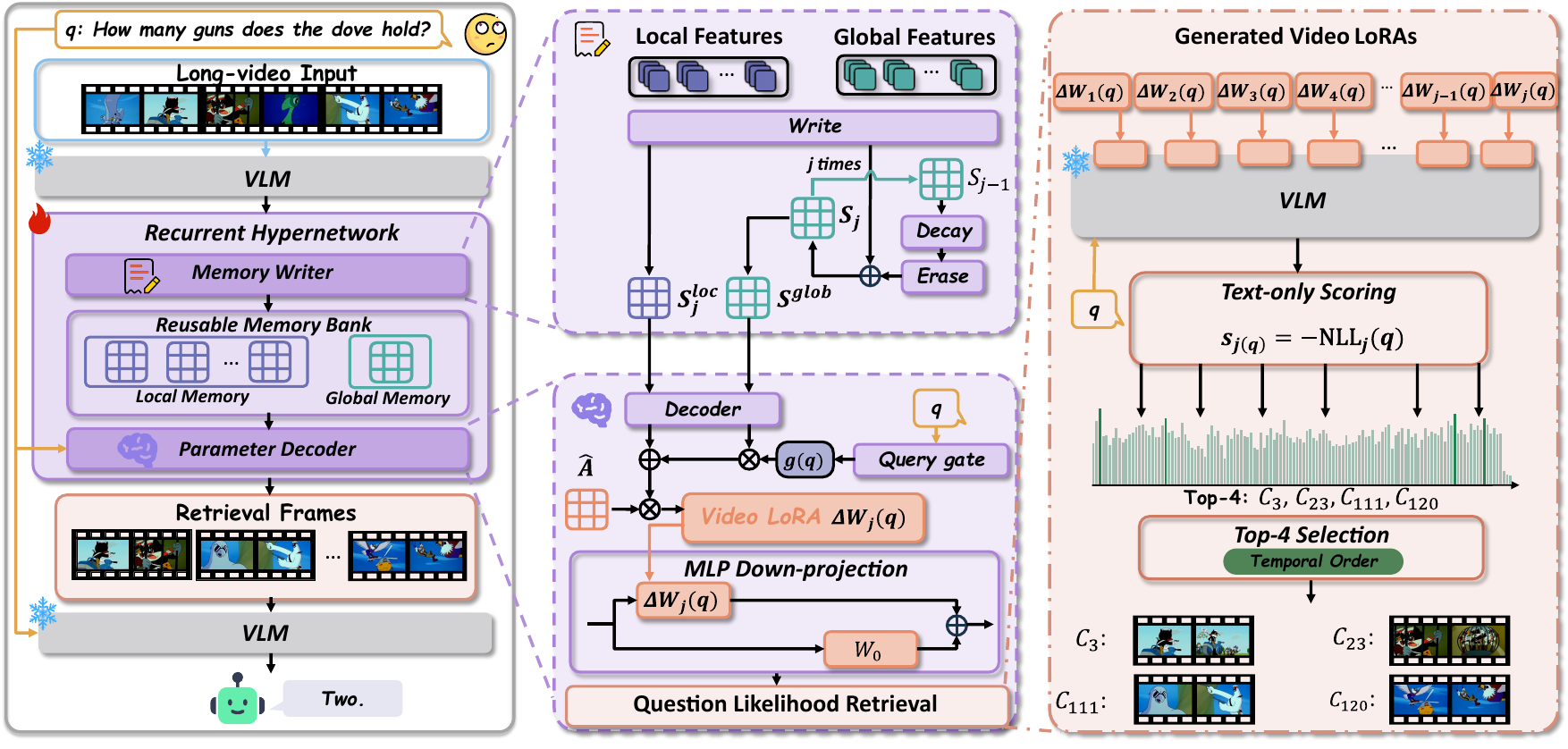}
    \caption{\textbf{Parametric memory retrieval in \method{}.}
    \textbf{Left:} A recurrent hypernetwork builds reusable video memories from frozen VLM features and generates parameters for frame retrieval. The frozen base VLM answers from the retrieved original frames.
    \textbf{Middle:} The memory writer stores local memories for individual chunks and accumulates a global memory from a sparse video overview. The parameter decoder generates chunk-specific LoRA updates $\Delta\mathbf{W}_j(q)$ for the VLM's MLP down-projections, with the query gate $g(q)$ controlling the global-memory contribution.
    \textbf{Right:} The VLM uses these updates to rank chunks by question likelihood with text-only inputs. The top-4 chunks provide 64 original frames in temporal order for answering without the retrieval LoRA updates.}
    \label{fig:pipeline}
\end{figure*}

A practical parametric memory for long videos must address two challenges. First, memory construction must scale to long visual sequences: iterative optimization adds preparation cost, while direct weight generation requires an efficient architecture to process them. Second, a compact memory must retain useful information even when later questions depend on brief events, small object attributes, or text appearing in a single frame. Locating the relevant segment can require less detail than answering the question from memory alone. This motivates our central idea: \textbf{use parametric memory to locate relevant evidence, and recover fine-grained details from the selected original frames.}
 
We introduce \textbf{\method{}}, a long-video understanding framework built around parametric memory retrieval. It constructs video memories with a recurrent hypernetwork whose memory writer has linear computational complexity in the number of visual tokens. For each query, the learned hypernetwork generates parameter updates from reusable video memory to rank segments by question likelihood. The model then answers from the selected original frames, retaining access to fine-grained visual evidence. The global memories also support video-level filtering for video-library retrieval.

We evaluate \method{} across 3 backbones and 4 long-video benchmarks. With Qwen3-VL-4B and 64 answering frames, it achieves state-of-the-art QA accuracy among the compared frame-selection methods on all four, outperforming uniform and dense-input baselines. For repeated queries on 5 LVBench videos (76 questions), \method{} reduces peak GPU memory from 64.9 to 13.4\,GiB and amortized time from 100.5 to 9.8\,s/query on one A800, yielding a $10.3\times$ speedup over full-context recomputation. Without additional training or question-to-video mappings, it also achieves 45.1\% QA accuracy using a top-20 shortlist from a 103-video library.

Our contributions are threefold:
\begin{itemize}
    \item To the best of our knowledge, we introduce the first framework that uses reusable parametric memory to retrieve original frames for hour-scale video understanding.
    \item We develop a \textbf{recurrent hypernetwork} with linear-complexity memory updates, together with a two-stage training procedure for visual information internalization and retrieval adaptation.
    \item We validate \method{} across 3 VLM backbones and 4 long-video benchmarks, demonstrating strong QA performance and efficient inference for repeated queries.
\end{itemize}

\section{Related Work}
\label{sec:formatting}

\subsection{Long Video Understanding}
Long videos produce visual token sequences that often exceed the context capacity of VLMs. To process longer videos, existing approaches extend context windows~\cite{zhang2024long,chen2025longvila} or maintain compact historical memories~\cite{song2024moviechat,he2024ma,wang2025videollamb}. Token compression reduces spatiotemporal redundancy through clustering, pruning, and hierarchical aggregation~\cite{jin2024chat,shen2024longvu,li2026videochat,shen2026fastvid}, but aggressive compression may discard details needed by individual questions. Query-aware methods select relevant frames within a limited budget, yet repeat relevance scoring and selection for each new question, incurring recurring costs even with cached visual features~\cite{tang2025adaptive,zhang2025q,li2026divide,zhao2026principled}. Agent-based systems, including VideoAgent~\cite{wang2024videoagent} and LongVideo-R1~\cite{qiu2026longvideo}, coordinate multiple foundation models through iterative tool calls, adding model dependencies and inference overhead. Video-EMem~\cite{chen2026videoemem} separates video writing from query-time retrieval using text-and-image memories. \method{} reuses parametric memories across questions and relies exclusively on the VLM backbone for visual feature extraction, without any additional feature extractor. The same backbone performs text-only question-likelihood scoring and answers from the selected original frames.

\subsection{Parametric Memory}
Parametric memory internalizes contextual knowledge into model parameters, reducing inference context and enabling reuse across queries. This idea has been widely explored in NLP through optimized KV prefixes~\cite{eyuboglu2026cartridges} and adapter generation~\cite{chen2025generative}. Text-to-LoRA~\cite{charakorn2025text} and Doc-to-LoRA~\cite{charakorn2026doctolora} use hypernetworks to generate adapters from input contexts, respectively. For video, NKR~\cite{guan2026content} optimizes video-specific adapters, and MIT$^3$~\cite{zhao2026mit3} improves this approach through causal layer selection and visual memory distillation. Frames2LoRA~\cite{suri2026frames2lora} generates adapters directly from visual representations. These methods enable answering without visual tokens, but preserving fine-grained spatiotemporal evidence in compressed parameters remains challenging. Test-time training (TTT) accumulates information through online weight updates~\cite{sun2024learning,behrouz2026titans}, with video extensions incorporating memory readers~\cite{sun2026videosalmonns} or short KV caches for recent evidence~\cite{chen2026streamttt}. \method{} builds query-independent memory banks without per-video optimization and reuses them across questions to generate parameter updates for retrieving original frames. This requires access to raw frames and incurs retrieval and visual-processing costs, while allowing fine-grained reasoning to use original evidence rather than compressed memory alone.

\section{Method}
\begin{figure}[!tbp]
    \centering
    \includegraphics[width=\linewidth,keepaspectratio]{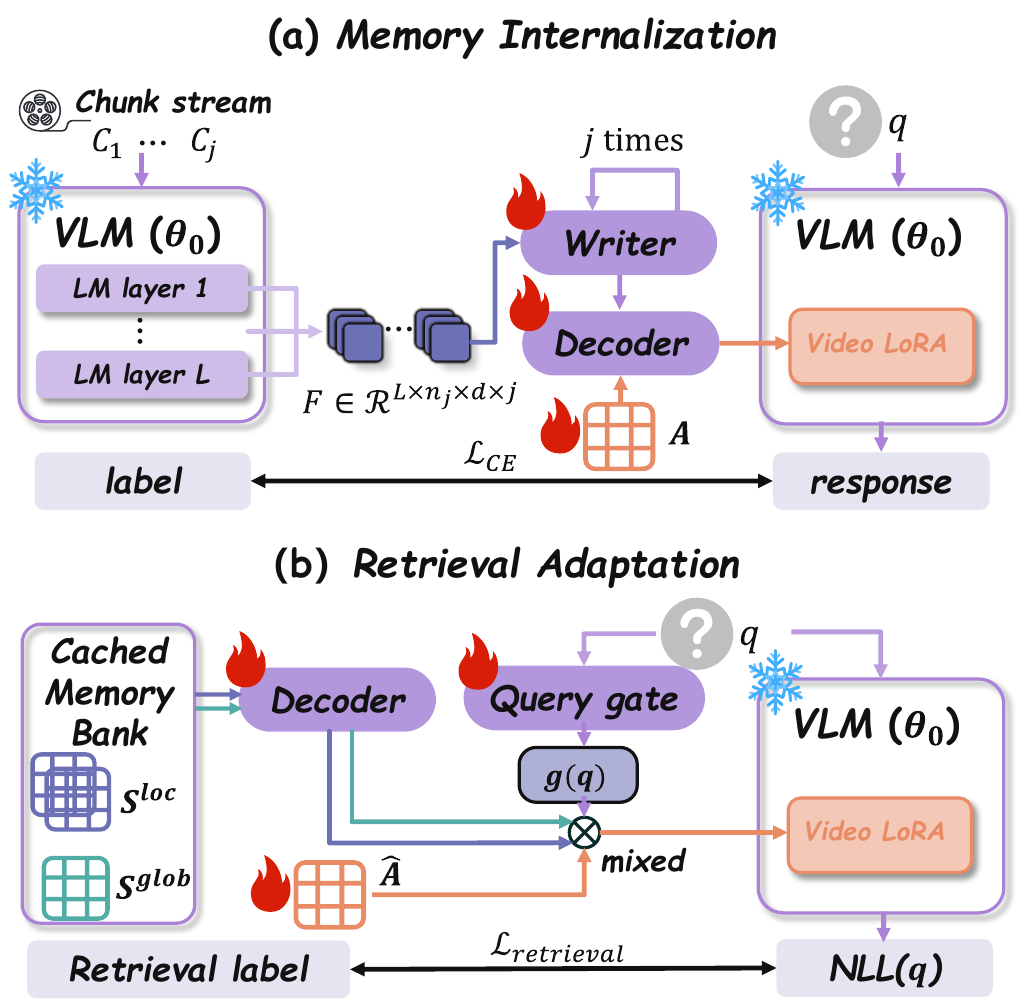}
    \caption{Two-stage training of \method{}; the VLM base weights remain frozen throughout.
    (a) Memory internalization trains the memory writer and decoder with response-token cross-entropy (Eq.~\ref{eq:memory_internalization_loss}).
    (b) Retrieval adaptation fixes the memory writer and trains the decoder increments and query gate within the parameter decoder from cached memories, using query NLL scores (Eq.~\ref{eq:retrieval_nll}) and the retrieval objective (Eq.~\ref{eq:retrieval_training_loss}).}
    \label{fig:training}
\end{figure}

As shown in Fig.~\ref{fig:pipeline}, \method{} separates \textbf{query-independent} memory construction from \textbf{query-dependent retrieval} and answering. Its recurrent hypernetwork comprises a memory writer and a parameter decoder, which contains a decoder and a query gate. The writer builds and caches local and global memories, while the parameter decoder generates LoRA~\cite{hu2022lora} updates from these memories for frame retrieval. The frozen base VLM then answers from the retrieved original frames. Fig.~\ref{fig:training} outlines the training procedure, and Appendix~\suppref{app:architecture} provides architectural details.

\subsection{Video Compression into Parametric Memory}
\label{sec:video_compression}
We define parametric video memory as a set of video-conditioned parameter updates that encode visual information used by a pretrained VLM. Given a video $\mathcal{V}$ and a VLM with frozen base parameters $\theta_0$, we learn a hypernetwork $H_\phi$ that compresses the video into LoRA updates $\Delta\theta_{\mathcal{V}}$. These updates allow the VLM to access the encoded video information when processing textual instructions:
\begin{equation}
    \Delta\theta_{\mathcal{V}} = H_\phi(\mathcal{V}),
    \qquad
    \theta_{\mathcal{V}} = \theta_0 + \Delta\theta_{\mathcal{V}},
    \label{eq:v2l}
\end{equation}
\noindent\textbf{Recurrent Hypernetwork Architecture.}
To handle long contexts, Doc-to-LoRA~\cite{charakorn2026doctolora} generates adapters for individual chunks and concatenates them along the rank dimension. Consequently, the adapter rank and storage grow with the number of chunks. Long videos produce extensive visual token sequences with substantial redundancy across neighboring frames, motivating a mechanism that consolidates information across chunks within a fixed memory capacity.

\begingroup
\setlength{\parskip}{0pt}
Fig.~\suppref{fig:method} in Appendix~\suppref{app:architecture} details the recurrent hypernetwork. Within the parameter decoder, the decoder maps these states to LoRA~\cite{hu2022lora} factors, while the query gate controls the global-memory contribution during retrieval. The memory writer and decoder have layer-specific parameters; the query gate is shared across target layers. Our memory writer adapts Gated DeltaNet-2 (GDN2)~\cite{hatamizadeh2026gated} to update once per video chunk. At each target layer, the frozen VLM provides visual features for successive video chunks. We omit the layer index for clarity. For chunk $j$ containing $n_j$ visual tokens, the writer produces keys $\mathbf{K}_j \in \mathbb{R}^{n_j \times r}$, values $\mathbf{V}_j \in \mathbb{R}^{n_j \times d_s}$, and input-dependent decay, erase, and write gates. Here, $r$ is the LoRA rank and $d_s$ is the memory-state width. The erase and write gates modulate the keys and values as
\par
\endgroup
\begin{equation}
    \mathbf{P}_j = \boldsymbol{\beta}_j \odot \mathbf{K}_j,
    \qquad
    \mathbf{U}_j = \boldsymbol{\omega}_j \odot \mathbf{V}_j,
\end{equation}
where $\boldsymbol{\beta}_j$ and $\boldsymbol{\omega}_j$ denote the erase and write gates, respectively, and $\odot$ denotes element-wise multiplication. Both gates are predicted from the current chunk features. Starting from $\mathbf{S}_0 = \mathbf{0}$, the memory state $\mathbf{S}_j \in \mathbb{R}^{r \times d_s}$ is updated by
\begin{equation}
    \begin{aligned}
        \widetilde{\mathbf{S}}_j
        &= \operatorname{Diag}(\boldsymbol{\alpha}_j)
           \mathbf{S}_{j-1}, \\
        \mathbf{S}_j
        &= \left(
            \mathbf{I}
            - \frac{\mathbf{K}_j^\top \mathbf{P}_j}{n_j}
           \right)\widetilde{\mathbf{S}}_j
           + \frac{\mathbf{K}_j^\top \mathbf{U}_j}{n_j}.
    \end{aligned}
    \label{eq:gdn2_memory_update}
\end{equation}
The decay gate $\boldsymbol{\alpha}_j \in (0,1)^r$ is computed from mean token-level gate logits. All token contributions use the same decayed state $\widetilde{\mathbf{S}}_j$ and are averaged by $n_j$ before updating the fixed-size memory.

At each target layer, let $\mathbf{W}_0$ denote the MLP down-projection matrix in the frozen base parameters $\theta_0$. For a video represented by $J$ chunks, the decoder maps the final state $\mathbf{S}_J$ to an update $\Delta\mathbf{W}_{\mathcal{V}}$, yielding the adapted matrix $\mathbf{W}_{\mathcal{V}}$:
\begin{equation}
    \begin{aligned}
        \mathbf{B}_{\mathcal{V}}
        &= \left[\operatorname{RMSNorm}(\mathbf{S}_J)\mathbf{\Theta}\right]^\top, \\
        \Delta\mathbf{W}_{\mathcal{V}}
        &= \mathbf{B}_{\mathcal{V}}\mathbf{A}, \\
        \mathbf{W}_{\mathcal{V}}
        &= \mathbf{W}_0 + \Delta\mathbf{W}_{\mathcal{V}},
    \end{aligned}
    \label{eq:memory_decoder}
\end{equation}
where $\operatorname{RMSNorm}$~\cite{zhang2019root} denotes row-wise RMS normalization and $\mathbf{\Theta}$ is a learned projection. The LoRA factor $\mathbf{A}$ is shared across videos, whereas $\mathbf{B}_{\mathcal{V}}$ is generated from the video-specific memory state. These layerwise matrix updates together constitute $\Delta\theta_{\mathcal{V}}$ in Eq.~\ref{eq:v2l}.

\noindent\textbf{Memory Internalization.}
Our goal is to write as much visual information as possible into parametric memory. To this end, we train the memory writer and decoder from scratch using a supervised learning curriculum, keeping the pretrained VLM frozen. The query gate is introduced during retrieval adaptation. The curriculum comprises three phases: pretraining, instruction tuning, and long-video extension. These phases progressively expose the hypernetwork to image and short-video descriptions, mixed image/video instruction--response pairs, and longer video sequences. Across all three phases, we minimize the cross-entropy loss on the target response tokens:
\begin{equation}
    \mathcal{L}_{\mathrm{CE}}(\phi)
    = -\frac{1}{T}\sum_{t=1}^{T}
      \log p_{\theta_{\mathcal{V}}}(y_t \mid q, y_{<t}),
    \label{eq:memory_internalization_loss}
\end{equation}
where $q$ is the textual instruction, $y=(y_1,\ldots,y_T)$ is the target response, and $y_{<t}$ denotes its preceding tokens. The video-conditioned parameters $\theta_{\mathcal{V}}$ are defined in Eq.~\ref{eq:v2l}.

\subsection{Parametric Memory Retrieval}
\label{sec:parametric_retrieval}
Video understanding often depends on fine-grained details, such as object attributes or text appearing in only a few frames. Although memory internalization captures high-level video semantics, these details may be difficult to recover from compressed memory alone. We therefore use the memory to locate query-relevant moments and retrieve original frames for answering.

\noindent\textbf{Query-Independent Memory Construction.}
We sample frames across the video $\mathcal{V}$ and divide them into $J$ candidate chunks. At each target layer, the local memory is the chunk-specific write term already computed in Eq.~\ref{eq:gdn2_memory_update}:
\begin{equation}
    \mathbf{S}_j^{\mathrm{loc}}
    = \frac{\mathbf{K}_j^\top\mathbf{U}_j}{n_j}.
    \label{eq:local_memory_write}
\end{equation}
The recurrence adds this term to the previous state after decay and erasure. We cache it as a by-product of the recurrent writer, reusing the same per-chunk projections. For global context, we apply the recurrence to a sparse overview sampled uniformly across the video and retain its final state $\mathbf{S}^{\mathrm{glob}}$. The local write terms describe individual segments, while the accumulated global state supplies video context. We cache these states and the original frame indices of each candidate chunk. The resulting bank is built once and reused across queries.

\noindent\textbf{Query-Dependent Retrieval.}
Given a query $q$, the parameter decoder uses the local and global memories to generate a LoRA update for each candidate chunk. Its decoder applies Eq.~\ref{eq:memory_decoder} with the adapted parameters $\widehat{\mathbf{A}}$ and $\widehat{\mathbf{\Theta}}$ to obtain $\mathbf{B}_j^{\mathrm{loc}}$ from $\mathbf{S}_j^{\mathrm{loc}}$ and $\mathbf{B}^{\mathrm{glob}}$ from $\mathbf{S}^{\mathrm{glob}}$. Its query gate maps the query's text representation to a scalar $g(q)$, which scales only the global contribution and is shared across target layers. The update at each layer is
\begin{equation}
    \Delta\mathbf{W}_j(q)
    =
    \left(\mathbf{B}_j^{\mathrm{loc}}
    + g(q)\mathbf{B}^{\mathrm{glob}}\right)
    \widehat{\mathbf{A}}.
    \label{eq:retrieval_weight_update}
\end{equation}
These layerwise updates form $\Delta\theta_j(q)$, giving the candidate-specific parameters $\theta_j(q)=\theta_0+\Delta\theta_j(q)$. The scorer processes the query and a fixed textual prompt $c$, with video information supplied by the generated weights. Question negative log-likelihood (NLL) can serve as a relevance signal for retrieval~\cite{sachan2022improving}. We similarly use the mean query NLL to measure the relevance of each
candidate chunk:
\begin{equation}
    \operatorname{NLL}_j(q)
    =
    -\frac{1}{|q|}\sum_{t=1}^{|q|}
    \log p_{\theta_j(q)}(q_t \mid c,q_{<t}),
    \label{eq:retrieval_nll}
\end{equation}
where $|q|$ is the query length, $q_t$ is its $t$-th token, and $q_{<t}$ denotes the preceding tokens. We select the $k$ chunks with the lowest NLL under a fixed frame budget. Their original frames are placed in temporal order and passed with $q$ to the VLM with base parameters $\theta_0$ for the final response.

\noindent\textbf{Retrieval Adaptation.}
We have obtained high-level local and global information, stored in $\mathbf{S}_j^{\mathrm{loc}}$ and $\mathbf{S}^{\mathrm{glob}}$, respectively. To improve retrieval while preserving the memory writer's encoding capability, we adapt the parameter decoder by training its decoder increments and query gate. All other parameters remain frozen. The adapted decoder uses $\widehat{\mathbf{A}}=\mathbf{A}+\delta\mathbf{A}$ and $\widehat{\mathbf{\Theta}}=\mathbf{\Theta}+\delta\mathbf{\Theta}$ at each target layer, with both increments initialized to zero. Local and global memories share these parameters. For each training query $q$, let $z_j$ be the annotated relevance grade of chunk $j$. We normalize the gains $2^{z_j}-1$ across chunks to obtain target weights $\pi_j(q)$. With scores $s_j(q)=-\operatorname{NLL}_j(q)$, we optimize the listwise ranking loss
\begin{equation}
    \mathcal{L}_{\mathrm{rank}}
    =
    -\sum_{j=1}^{J}\pi_j(q)
    \log
    \frac{\exp(s_j(q)/\tau)}
         {\sum_{i=1}^{J}\exp(s_i(q)/\tau)},
    \label{eq:retrieval_ranking_loss}
\end{equation}
where $\tau$ is the score temperature. The full objective is
\begin{equation}
    \begin{aligned}
        \mathcal{L}_{\mathrm{retrieval}}
        ={}& \mathcal{L}_{\mathrm{rank}}
        + \lambda_{\mathrm{cf}}\mathcal{L}_{\mathrm{cf}} \\
        &+ \lambda_{\mathrm{pos}}\mathcal{L}_{\mathrm{pos}}
        + \lambda_{\mathrm{anchor}}\mathcal{L}_{\mathrm{anchor}},
    \end{aligned}
    \label{eq:retrieval_training_loss}
\end{equation}
where the $\lambda$ terms weight the auxiliary losses. The counterfactual term $\mathcal{L}_{\mathrm{cf}}$ compares the correct global memory with one from another video. It penalizes cases where the correct memory does not reduce the ranking loss by a margin. The positive term $\mathcal{L}_{\mathrm{pos}}$ requires high-relevance chunks to score above the frozen local-memory readout by a margin, weighted by their normalized relevance gains. For $\mathcal{L}_{\mathrm{anchor}}$, each decoder increment is normalized by the root-mean-square magnitude of its original $\mathbf{A}$ or $\mathbf{\Theta}$ matrix. The loss averages the squared normalized increments. The query losses are averaged during training, with a warm-up on the counterfactual weight.

\section{Experiments}
\setcounter{dbltopnumber}{1}
\begin{table*}[t]
    \centering
    \caption{\textbf{Comparison with existing methods on four long-video understanding benchmarks.}
    Scores are reported in percent. Colors indicate method categories:
    \protect\colorbox{tblClosed}{closed-source models},
    \protect\colorbox{tblOpen}{open-source baselines},
    \protect\colorbox{tblFrame}{frame selection methods}, and
    \protect\colorbox{tblParam}{parametric memory methods}.}
    \label{tab:long_video_comparison}
    \small
    \vspace{-5pt}
    \setlength{\tabcolsep}{1.5pt}
    \renewcommand{\arraystretch}{1.0}
    \begin{tabularx}{\textwidth}{@{}
        >{\raggedright\arraybackslash}p{0.34\textwidth}
        >{\centering\arraybackslash}p{0.15\textwidth}c
        >{\hsize=1.15\hsize\linewidth=\hsize\centering\arraybackslash}X
        >{\hsize=0.95\hsize\linewidth=\hsize\centering\arraybackslash}X
        >{\hsize=1.05\hsize\linewidth=\hsize\centering\arraybackslash}X
        >{\hsize=0.85\hsize\linewidth=\hsize\centering\arraybackslash}X@{}}
        \toprule
        \textbf{Method} & \textbf{Backbone}
        & \textbf{\#Frames}
        & \makecell{\textbf{LongVideo}\\\textbf{Bench (val)}}
        & \textbf{LVBench}
        & \makecell{\textbf{CG-Bench}\\\textbf{(Mini)}}
        & \makecell{\textbf{MLVU}\\\textbf{(M-Avg)}} \\
        \midrule
        \multicolumn{7}{@{}l}{\textit{Closed-source models}} \\
        \cellcolor{tblClosed}GPT-5.4-mini~\cite{openai2026gpt54mini} & \tblNA & $64$ & 65.4 & 49.2 & 47.7 & 69.0 \\
        \cellcolor{tblClosed}Gemini 3.1 Flash-Lite Preview~\cite{google2026gemini31flashlite} & \tblNA & $64$ & 61.3 & 50.5 & 49.8 & 69.1 \\
        \midrule
        \multicolumn{7}{@{}l}{\textit{Open-source models}} \\
        \cellcolor{tblOpen}InternVL3.5-8B~\cite{wang2025internvl3} & \tblNA & $64$ & 59.7 & 43.7 & 41.1 & 69.1 \\
        \cellcolor{tblOpen}LLaVA-Video-7B~\cite{zhang2025llavavideovideoinstructiontuning} & \tblNA & $64$ & 58.2 & 42.6 & 36.5 & 68.1 \\
        \cellcolor{tblOpen}Qwen2.5-VL-7B~\cite{bai2025qwen25vl} & \tblNA & $2\,\mathrm{fps}\,(768)$ & 60.4 & 41.4 & 39.9 & 72.0 \\
        \cellcolor{tblOpen}Qwen3-VL-8B~\cite{bai2025qwen3} & \tblNA & $2\,\mathrm{fps}\,(2048)$ & 64.7 & 57.2 & 50.5 & 76.1 \\
        \cellcolor{tblOpen}SmolVLM2-2.2B~\cite{marafioti2025smolvlm} & \tblNA & $64$ & 50.8 & 36.3 & 27.0 & 53.2 \\
        \midrule
        \multicolumn{7}{@{}l}{\textit{Frame selection methods}} \\
        \cellcolor{tblFrame}\makebox[0.205\textwidth][l]{AKS~\cite{tang2025adaptive}}CVPR 2025 & Qwen3-VL-4B & $2\,\mathrm{fps}\,(2048)\!\to\!64$ & 66.3 & 48.2 & 45.2 & 71.3 \\
        \cellcolor{tblFrame}\makebox[0.205\textwidth][l]{Q-Frame~\cite{zhang2025q}}ICCV 2025 & Qwen3-VL-4B & $2\,\mathrm{fps}\,(2048)\!\to\!64$ & 66.4 & 48.8 & 46.9 & 72.1 \\
        \cellcolor{tblFrame}\makebox[0.205\textwidth][l]{OTFS~\cite{zhao2026principled}}NeurIPS 2026 & Qwen3-VL-4B & $2\,\mathrm{fps}\,(2048)\!\to\!64$ & 67.5 & 52.6 & 49.2 & 74.3 \\
        \midrule
        \multicolumn{7}{@{}l}{\textit{Parametric memory methods}} \\
        \cellcolor{tblParam}\makebox[0.205\textwidth][l]{NKR~\cite{guan2026content}}arXiv 2606 & Qwen3-14B & $\mathrm{N/A}\!\to\!0$ & \tblNA & 48.8 & \tblNA & \tblNA \\
        \cellcolor{tblParam}\makebox[0.205\textwidth][l]{MIT$^3$~\cite{zhao2026mit3}}arXiv 2610 & Qwen3-VL-8B & $\mathrm{N/A}\!\to\!0$ & 58.5 & 43.5 & \tblNA & \tblNA \\
        \cellcolor{tblParam}\makebox[0.205\textwidth][l]{video-SALMONN S~\cite{sun2026videosalmonns}$^{\ddagger}$}ICML 2026 & Qwen3-VL-8B & $2\,\mathrm{fps}\,(2048)\!\to\!{\sim}213$ & 60.8 & 50.5 & 46.0 & 74.7 \\
        \cellcolor{tblParam}\makebox[0.205\textwidth][l]{Frames2LoRA~\cite{suri2026frames2lora}}arXiv 2606 & SmolVLM2-2.2B & $2\,\mathrm{fps}\,(2048)\!\to\!0$ & 38.4 & 19.4 & 17.2 & 9.4 \\
        \cellcolor{tblParam}\makebox[0.205\textwidth][l]{StreamTTT~\cite{chen2026streamttt}$^{\dagger}$}arXiv 2608 & Qwen3-VL-4B & $2\,\mathrm{fps}\,(2048)\!\to\!{\sim}64$ & 50.7 & 37.9 & 30.7 & 57.9 \\
        \midrule
        \multicolumn{7}{@{}l}{\textit{Qwen baselines and \method{}}} \\
        \cellcolor{tblOpen}Qwen3-VL-4B~\cite{bai2025qwen3} & \tblNA & $2\,\mathrm{fps}\,(2048)$ & 64.1 & 55.3 & 47.9 & 73.4 \\
        \cellcolor{tblOpen}Qwen3-VL-4B & \tblNA & $64$ & 62.9 & 43.5 & 42.0 & 66.5 \\
        \cellcolor{tblParam}\textbf{\method{}} & \textbf{Qwen3-VL-4B} & $2\,\mathrm{fps}\,(2048)\!\to\!64$ & 69.7 & 56.9 & 52.2 & 74.9 \\
        \cmidrule(lr){1-7}
        \cellcolor{tblOpen}Qwen3.5-4B~\cite{qwen3.5} & \tblNA & $2\,\mathrm{fps}\,(2048)$ & 62.2 & 55.4 & 54.8 & 77.3 \\
        \cellcolor{tblOpen}Qwen3.5-4B & \tblNA & $64$ & 56.5 & 41.5 & 43.3 & 68.3 \\
        \cellcolor{tblParam}\textbf{\method{}} & \textbf{Qwen3.5-4B} & $2\,\mathrm{fps}\,(2048)\!\to\!64$ & 64.0 & 58.2 & 56.0 & 74.5 \\
        \cmidrule(lr){1-7}
        \cellcolor{tblOpen}Qwen3.5-9B~\cite{qwen3.5} & \tblNA & $2\,\mathrm{fps}\,(2048)$ & 65.1 & 60.6 & 55.0 & 78.6 \\
        \cellcolor{tblOpen}Qwen3.5-9B & \tblNA & $64$ & 60.4 & 46.9 & 45.9 & 69.0 \\
        \cellcolor{tblParam}\textbf{\method{}} & \textbf{Qwen3.5-9B} & $2\,\mathrm{fps}\,(2048)\!\to\!64$ & 67.8 & 62.4 & 58.9 & 75.4 \\
        \bottomrule
    \end{tabularx}
    \par\smallskip
    \begin{minipage}{\textwidth}
        \footnotesize
        $2\,\mathrm{fps}\,(N)$ denotes 2 fps sampling capped at $N$ frames; standalone $64$ denotes uniform sampling.
        Arrows indicate input sampling $\to$ answering visual context (frames or frame equivalents; $0$: no visual tokens). $\mathrm{N/A}$ denotes an unavailable input sampling specification.
        $^{\dagger}$StreamTTT's 4K-token KV cache corresponds to approximately 64 frames at the configured pixel budget, ignoring text-token overhead.
        $^{\ddagger}$video-SALMONN S's frame equivalent is $16{,}384$ visual memory tokens divided by measured visual tokens per frame, averaged over 103 LVBench videos.
    \end{minipage}
    \vspace{-12pt}
\end{table*}

\subsection{Experimental Settings}
\noindent\textbf{Backbones and Benchmarks.} Our experiments assess \method{} using Qwen3-VL-4B~\cite{bai2025qwen3}, Qwen3.5-4B~\cite{qwen3.5}, and Qwen3.5-9B~\cite{qwen3.5} as VLM backbones on the following long-video understanding benchmarks:

\begin{itemize}
    \item \textbf{LongVideoBench (val)}~\cite{wu2024longvideobench} comprises 1,337 multiple-choice questions over 753 videos lasting up to 1 hour, covering perception and relation reasoning.

    \item \textbf{LVBench}~\cite{wang2025lvbench} features 103 videos averaging 68.4 minutes and 1,549 questions, covering six abilities, including event understanding, temporal grounding, and key information retrieval. We report QA accuracy (\%).

    \item \textbf{CG-Bench (Mini)}~\cite{chen2025cg} includes 3,000 questions over 1,118 videos averaging 27.9 minutes, covering perception, reasoning, and hallucination under the long-video multiple-choice setting.

    \item \textbf{MLVU}~\cite{zhou2025mlvu} contains 2,174 development questions across seven multiple-choice tasks, including plot understanding, anomaly recognition, and action counting. M-Avg is the unweighted mean of the seven task accuracies.
\end{itemize}

\noindent\textbf{Training Settings.}
The VLM remains frozen throughout training. During \textbf{Memory internalization}, we train the memory writer and decoder. Training data are sampled from LLaVA-OneVision-1.5~\cite{an2025llavaonevision15fullyopenframework}, LLaVA-OneVision-2~\cite{an2026llavaonevision2nextgenerationperceptualintelligence}, FineVision~\cite{wiedmann2025finevision}, LLaVA-Video-178K~\cite{zhang2025llavavideovideoinstructiontuning}, and VideoChat-Flash~\cite{li2026videochat}. Memory internalization has three phases: pretraining, instruction tuning, and long-video extension. During \textbf{Retrieval adaptation}, we train only the decoder increments and query gate within the parameter decoder. GenS-Video-150K~\cite{yao2025generative} provides video--query pairs and frame-level relevance scores from 1 to 5. Higher scores indicate greater relevance to the query. We train our hypernetwork on NVIDIA A800 GPUs. With Qwen3-VL-4B, memory internalization and retrieval adaptation require 284.5 and 57.3 GPU hours, respectively. Further training details are provided in Appendix~\suppref{app:training}.

\noindent\textbf{Evaluation Settings.}
We use VLMEvalKit~\cite{duan2024vlmevalkit} as our evaluation framework. \textbf{Uniform-64} samples 64 evenly spaced frames from each video. The \textbf{2 fps(2,048)} setting follows the video sampling protocol in the Qwen3-VL technical report~\cite{bai2025qwen3}. It samples at 2 fps and keeps at most 2,048 frames per video. At inference, \method{} uses 16 original frames per chunk and up to 384 frames for the global overview. We select the top-4 chunks and feed 64 frames to the VLM in temporal order. For Qwen3.5~\cite{qwen3.5}, we disable thinking and follow the sampling settings for non-thinking general tasks in the official Hugging Face model cards. We evaluate Qwen2.5-VL-7B~\cite{bai2025qwen25vl} at 2 fps(768) following the official setting; LLaVA-Video-7B~\cite{zhang2025llavavideovideoinstructiontuning} uses uniform-64 sampling with its native video preprocessing. Additional inference and evaluation details are provided in Appendix~\suppref{app:evaluation}.

\subsection{Experimental Results}

\noindent\textbf{Main Results.}
As shown in Table~\ref{tab:long_video_comparison}, \method{} with Qwen3-VL-4B improves over uniform sampling by 6.8\%--13.4\% across the four benchmarks under the same 64-frame answering budget, with the largest gain on LVBench. It also outperforms the corresponding dense-input baseline on all four benchmarks. Results with Qwen3.5-4B and Qwen3.5-9B further support the effectiveness of \method{} across different VLM backbones.

Compared with frame-selection methods, \method{} outperforms AKS~\cite{tang2025adaptive}, Q-Frame~\cite{zhang2025q}, and OTFS~\cite{zhao2026principled} on all four benchmarks using the same Qwen3-VL-4B backbone and 64-frame answering budget. The gains over OTFS, the strongest frame-selection baseline in our comparison, range from 0.6\% to 4.3\%. Moreover, retrieval and answering share a single VLM backbone, whereas OTFS additionally uses an 80B model for query classification.

Compared with parametric memory methods, our Qwen3-VL-4B model outperforms video-SALMONN S~\cite{sun2026videosalmonns} on all four benchmarks and the reported MIT$^3$~\cite{zhao2026mit3} results on both available benchmarks, although both baselines use Qwen3-VL-8B. On LVBench, the respective gains are 6.4\% and 13.4\%.

\noindent\textbf{Inference Efficiency.}
Table~\ref{tab:query_efficiency} evaluates repeated-query inference with Qwen3-VL-4B on five LVBench videos (76 questions), using a single NVIDIA A800 (80GB). \method{} achieves 9.8\,s/query, compared with 11.4 for KV reuse, 12.9 for AKS, and 100.5 for full recomputation. Its peak GPU memory is 13.4\,GiB, compared with 64.8 and 64.9\,GiB for KV reuse and full recomputation, respectively. For \method{} and AKS, models for different stages run separately. We divide each video's total preparation, retrieval, and answering time by its number of questions, then average these per-query times across videos. Further details are provided in Appendix~\suppref{app:efficiency}.

Per-video preparation further distinguishes the memory approaches. MIT$^3$~\cite{zhao2026mit3} reports approximately 70 minutes to internalize a one-hour video with an 8B backbone on four NVIDIA A100 GPUs. In our five-video evaluation, \method{} with Qwen3-VL-4B requires 80.5\,s/video for memory construction and frame preparation on one NVIDIA A800 GPU, avoiding video-specific data synthesis and gradient-based adaptation.

\begingroup
\setlength{\intextsep}{4pt}
\begin{table}[H]
    \centering
    \captionsetup{skip=5pt}
    \caption{Inference efficiency for questions on
    5 LVBench videos of varying lengths (76 questions)}
    \label{tab:query_efficiency}

    \begingroup
    \footnotesize
    \setlength{\tabcolsep}{2pt}
    \renewcommand{\arraystretch}{1.0}
    \renewcommand{\tabularxcolumn}[1]{m{#1}}

    \begin{tabularx}{\columnwidth}{
        @{}
        >{\raggedright\arraybackslash}m{0.30\columnwidth}
        *{5}{>{\centering\arraybackslash}X}
        @{}
    }
        \toprule
        Method
        & Prep.\,$\downarrow$
        & Ret.\,$\downarrow$
        & Ans.\,$\downarrow$
        & Amort.\,$\downarrow$
        & GPU\,$\downarrow$ \\
        \midrule

        Uniform-64
        & 3.0 & \tblNA & 2.5 & 2.7
        & 13.1 \\

        Full ctx. (recompute)
        & 65.0 & \tblNA & 96.1 & 100.5 & 64.9 \\

        Full ctx. (KV reuse)
        & 160.4 & \tblNA & 0.7 & 11.4 & 64.8 \\
        \midrule

        AKS~\cite{tang2025adaptive}
        & 73.8 & 4.2 & 3.7 & 12.9 & 13.1 \\

        OTFS~\cite{zhao2026principled}
        & \tblNA & \tblNA & \tblNA & \tblNA
        & OOM$^{\dagger}$ \\

        \addlinespace[2pt]
        \method{}
        & 80.5 & 1.3 & 3.2 & 9.8 & 13.4 \\

        \bottomrule
    \end{tabularx}

    \par\smallskip
    \begin{minipage}{\columnwidth}
        \footnotesize
        Prep.: preparation (s/video);
        Ret.: retrieval, Ans.: answering, and Amort.: amortized
        time (s/query);
        GPU: peak GPU memory (GiB); ctx.: context.
        All measurements were conducted on a single NVIDIA A800
        GPU (80GB).
        $^{\dagger}$OTFS encounters OOM when loading its 80B classifier.
    \end{minipage}
    \endgroup
\end{table}
\endgroup

\setlength{\dbltextfloatsep}{10pt plus 2pt minus 2pt}
\begin{figure*}[!t]
    \centering
    \includegraphics[width=\textwidth]{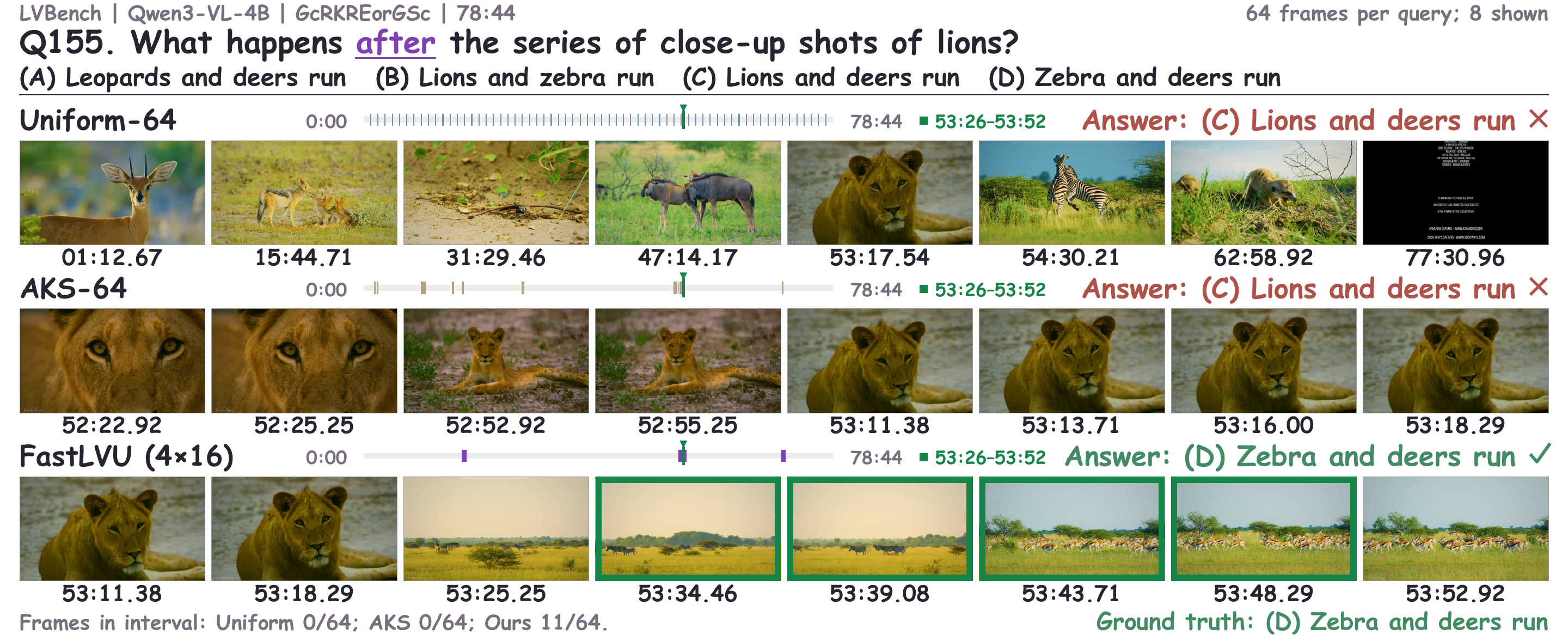}
    \vspace{-20pt}
    \caption{\textbf{Qualitative comparison on LVBench.}
    \method{} retrieves scenes of zebras and deer running after the lion close-ups and answers correctly. AKS's BLIP-based frame selection focuses more on the lions, leading to an incorrect answer.
    We show 8 representative frames per method and mark all 64 input frames on the timeline; green highlights the annotated evidence interval and corresponding frames.}
    \label{fig:successful_case}
\end{figure*}

\setlength{\intextsep}{4pt}
\setlength{\textfloatsep}{8pt plus 2pt minus 2pt}
\setlength{\floatsep}{6pt plus 1pt minus 1pt}
\noindent\textbf{Extension to Video Library Retrieval.}
\method{} can be extended to video-library retrieval without additional training. On LVBench, we evaluate video-library QA without specifying which video each question refers to. This simple extension gives the global memory $\mathbf{S}^{\mathrm{glob}}$ an additional role in video-level retrieval. For each query, we use the global memories to rank videos and retain the top-$K$ candidates, then apply \method{} to rank chunks within this shortlist. The four highest-ranked chunks provide 64 original frames for answering.

We compare against Caption + BM25~\cite{robertson2009probabilistic}, which retrieves chunks through generated captions, and AKS~\cite{tang2025adaptive}, which selects 64 frames from the full library. Table~\ref{tab:caption_and_corpus_retrieval} reports memory construction time, retrieval time, and QA accuracy. With construction time normalized to 8 NVIDIA A800 GPUs, our memory bank takes about 20.0 minutes, compared with 22.0 hours for the caption baseline. BM25 has faster online retrieval ($<0.1$ vs.\ 22.3\,s/query), while \method{} with $K=20$ achieves 45.1\% QA accuracy, exceeding Caption + BM25 by 8.9\% under the same 64-frame answering budget.

\begin{table}[!htbp]
    \centering
    \captionsetup{skip=5pt}
    \caption{Construction cost, retrieval time, and QA accuracy on the 103-video library without specifying which video each question refers to. \method{} retains the top-20 videos; all methods answer with 64 frames.}
    \label{tab:caption_and_corpus_retrieval}
    \small
    \setlength{\tabcolsep}{3pt}
    \renewcommand{\arraystretch}{1.0}
    \begin{tabularx}{\columnwidth}{@{}Xrrr@{}}
        \toprule
        \textbf{Method}
        & \makecell{\textbf{Memory}\\\textbf{construction}}
        & \makecell{\textbf{Retrieval}\\\textbf{(s/query)}}
        & \makecell{\textbf{QA Acc.}\\\textbf{(\%)}} \\
        \midrule
        Caption + BM25~\cite{robertson2009probabilistic} & 22.0 h & $<0.1$ & 36.2 \\
        AKS~\cite{tang2025adaptive} & 37.4 min & 94.0 & 37.6 \\
        \textbf{\method{}} & 20.0 min & 22.3 & \textbf{45.1} \\
        \bottomrule
    \end{tabularx}
    \par\smallskip
\end{table}

\begin{table}[!htbp]
    \centering
    \captionsetup{skip=5pt}
    \renewcommand{\arraystretch}{1.0}
    \caption{Scaling the candidate-video budget $K$ in \method{}. The library contains 103 videos, and the answering budget stays at 64 frames.}
    \label{tab:corpus_video_scaling}
    \small
    \setlength{\tabcolsep}{2pt}
    \renewcommand{\arraystretch}{1.0}
    \begin{tabularx}{\columnwidth}{@{}l*{5}{>{\centering\arraybackslash}X}@{}}
        \toprule
        \textbf{Top-$K$ videos} & \textbf{5} & \textbf{10} & \textbf{20} & \textbf{40} & \textbf{50} \\
        \midrule
        Retrieval (s/query) & \textbf{6.2} & 11.6 & 22.3 & 43.8 & 54.5 \\
        QA Acc.\ (\%) & 41.4 & 43.2 & 45.1 & 46.3 & \textbf{46.6} \\
        \bottomrule
    \end{tabularx}
\end{table}

Table~\ref{tab:corpus_video_scaling} shows diminishing returns from increasing $K$. Expanding the shortlist from 20 to 50 videos improves QA accuracy by only 1.5\%, from 45.1\% to 46.6\%, while retrieval time increases from 22.3 to 54.5\,s per query. At $K=20$, the global-memory filter already retains the source video for 81.3\% of queries while selecting fewer than one fifth of the library. This supports reusing $\mathbf{S}^{\mathrm{glob}}$ for effective video-level filtering before fine-grained chunk retrieval.

\subsection{Ablation Studies}
We conduct ablation studies to examine the memory design, retrieval objective, and training granularity of \method{}. Unless otherwise specified, we evaluate on LVBench with Qwen3-VL-4B and report QA accuracy (\%).

\noindent\textbf{Memory Use and Retrieval Adaptation.}
Table~\ref{tab:retrieval_adaptation_ablation} compares retrieval-based QA with direct QA from memory built from 384 uniformly sampled frames. Retrieved-frame QA achieves 56.9\% and 62.4\%, compared with 30.6\% and 29.0\% for memory-only QA, motivating access to original evidence. Before retrieval adaptation, the internalization decoder scores local memories.

\begin{table}[!htbp]
    \centering
    \caption{Memory use and retrieval adaptation on LVBench. Scores are QA accuracy (\%).}
    \label{tab:retrieval_adaptation_ablation}
    \small
    \setlength{\tabcolsep}{2.5pt}
    \renewcommand{\arraystretch}{1.0}
    \begin{tabularx}{\linewidth}{@{}Xrr@{}}
        \toprule
        \textbf{Setting} & \textbf{Qwen3-VL-4B} & \textbf{Qwen3.5-9B} \\
        \midrule
        \multicolumn{3}{@{}l}{\textit{Retrieved-frame QA (64 answering frames)}} \\
        \textbf{w/ retrieval adaptation} & \textbf{56.9} & \textbf{62.4} \\
        w/o retrieval adaptation & 48.7 & 55.1 \\
        \midrule
        \multicolumn{3}{@{}l}{\textit{Memory-only QA (0 answering frames)}} \\
        Uniform 384 & 30.6 & 29.0 \\
        \bottomrule
    \end{tabularx}
\end{table}

\noindent\textbf{Recurrent Writer and Global Memory.}
For each writer, we hold its trained decoder fixed when comparing global memory on and off (Table~\ref{tab:writer_memory_ablation}). GDN2 achieves 56.9\% with global memory. Removing global memory reduces QA accuracy by 0.3\%, 0.1\%, and 1.1\% for GDN2~\cite{hatamizadeh2026gated}, GDN~\cite{yang2025gated}, and Mamba2~\cite{dao2024transformers}, respectively.

\begin{table}[!htbp]
    \centering
    \caption{Recurrent writer, global memory, and training chunk size on LVBench (Qwen3-VL-4B). Scores are QA accuracy (\%).}
    \label{tab:training_writer_ablation}
    \vspace{-5pt}
    \small
    \setlength{\tabcolsep}{2pt}
    \renewcommand{\arraystretch}{1.0}
    \begin{subtable}[t]{0.60\linewidth}
        \centering
        \caption{Writer and memory}
        \label{tab:writer_memory_ablation}
        \begin{tabular*}{\linewidth}{@{\extracolsep{\fill}}lrr@{}}
            \toprule
            \textbf{Writer} & \textbf{w/} $\mathbf{S}^{\mathrm{glob}}$ & \textbf{w/o} $\mathbf{S}^{\mathrm{glob}}$ \\
            \midrule
            \textbf{GDN2}~\cite{hatamizadeh2026gated} & \textbf{56.9} & \textbf{56.6} \\
            GDN~\cite{yang2025gated} & 55.9 & 55.8 \\
            Mamba2~\cite{dao2024transformers} & 55.2 & 54.1 \\
            \bottomrule
        \end{tabular*}
    \end{subtable}%
    \hspace{0.04\linewidth}%
    \begin{subtable}[t]{0.36\linewidth}
        \centering
        \caption{Training chunk size}
        \label{tab:training_chunk_ablation}
        \begin{tabular*}{\linewidth}{@{\extracolsep{\fill}}lr@{}}
            \toprule
            \textbf{Frames} & \textbf{QA Acc.\ (\%)} \\
            \midrule
            4 & 55.7 \\
            \textbf{8} & \textbf{56.9} \\
            \textbf{16} & \textbf{56.9} \\
            \bottomrule
        \end{tabular*}
    \end{subtable}
    \vspace{-10pt}
\end{table}

\noindent\textbf{Retrieval Loss.}
Table~\ref{tab:loss_ablation} removes each auxiliary term from Eq.~\ref{eq:retrieval_training_loss}, retaining the ranking loss throughout. The full objective achieves 56.9\%. Removing the positive term causes the largest decrease of 1.2\%, followed by the anchor (0.8\%) and counterfactual (0.2\%) terms, supporting all three auxiliary constraints in this experiment.

\begin{table}[!htbp]
    \centering
    \caption{Retrieval loss and memory-internalization window size on LVBench (Qwen3-VL-4B).}
    \small
    \setlength{\tabcolsep}{2.5pt}
    \renewcommand{\arraystretch}{1.0}
    \vspace{-5pt}
    \begin{subtable}[t]{0.55\linewidth}
        \centering
        \caption{Retrieval loss}
        \label{tab:loss_ablation}
        \begin{tabular*}{\linewidth}{@{\extracolsep{\fill}}lr@{}}
            \toprule
            \textbf{Setting} & \textbf{QA Acc.\ (\%)} \\
            \midrule
            \textbf{Full} & \textbf{56.9} \\
            w/o CF & 56.7 \\
            w/o Positive & 55.7 \\
            w/o Anchor & 56.1 \\
            \bottomrule
        \end{tabular*}
    \end{subtable}%
    \hfill
    \begin{subtable}[t]{0.40\linewidth}
        \centering
        \caption{Window size}
        \label{tab:training_window_ablation}
        \begin{tabular*}{\linewidth}{@{\extracolsep{\fill}}lr@{}}
            \toprule
            \textbf{Tokens} & \textbf{QA Acc.\ (\%)} \\
            \midrule
            512 & 56.0 \\
            \textbf{1024} & \textbf{56.9} \\
            2048 & 55.8 \\
            \bottomrule
        \end{tabular*}
    \end{subtable}
\end{table}

\noindent\textbf{Chunk Size during Retrieval Adaptation.}
GenS-Video-150K~\cite{yao2025generative} supplies sparse frame images, so we examine their grouping for transfer to video retrieval. Keeping the internalization checkpoint and 16-frame inference chunks fixed, our 8-image training chunks match 16-image chunks and outperform 4-image chunks (Table~\ref{tab:training_chunk_ablation}).

\noindent\textbf{Window Size during Memory Internalization.}
TTT studies commonly ablate update chunk size, as in In-Place TTT~\cite{feng2026place}. We similarly vary the number of visual tokens per writer update to examine the effect of window size during memory internalization. Splitting or merging variable-length windows gives nominal sizes of 512, 1,024, and 2,048 tokens. We retrain both stages with retrieval-adaptation and inference settings fixed; the default window performs best (Table~\ref{tab:training_window_ablation}).

\subsection{Case Study}
\label{sec:case_study}
Fig.~\ref{fig:successful_case} shows \method{} answering what follows a series of lion close-ups in a 79-minute wildlife video. Its retrieved chunks preserve the transition to zebras and deer running, providing the temporal evidence needed to answer correctly.
Additional results are provided in Appendix~\suppref{app:additional_results}.

\section{Conclusion}
We presented \method{}, a long-video understanding framework that uses reusable parametric memory to select visual evidence. Its recurrent hypernetwork constructs local and global memories and generates chunk-specific parameter updates for question-likelihood scoring. Answering from the retrieved original frames preserves access to visual details while avoiding repeated full-context processing. With Qwen3-VL-4B and 64 answering frames, \method{} achieves state-of-the-art QA accuracy among the compared frame-selection methods on four benchmarks. In our repeated-query evaluation, it delivers a $10.3\times$ amortized speedup and 79.4\% lower peak GPU memory than full-context recomputation. The same memories also support question answering across video libraries without specifying which video each question refers to.

\noindent\textbf{Limitations.}
FastLVU uses fixed-size video chunks, which may split events across chunk boundaries. Content-aware chunking is a direction for future work.

{
    \small
    \bibliographystyle{ieeenat_fullname}
    \bibliography{main}
}

\newcommand{\fastlvumergedappendix}{}
\clearpage
\appendix
\ifdefined\fastlvumergedappendix\else
\setcounter{page}{1}
\renewcommand{\thepage}{S\arabic{page}}
\fi
\counterwithin{figure}{section}
\counterwithin{table}{section}
\counterwithin{equation}{section}
\captionsetup[figure]{font=normalsize}

\onecolumn
\begingroup
\ifdefined\nolinenumbers\nolinenumbers\fi
\pdfbookmark[0]{Appendix}{supplementary}
\begin{center}
    {\Large\textbf{Appendix}\par}
\end{center}
\vspace{1em}
{\Large\textbf{Contents}\par}
\vspace{0.5em}
\large
\startcontents[supplementary]
\printcontents[supplementary]{supp}{1}[2]{}
\endgroup

\twocolumn[{%
    \centering
    \begin{minipage}{\textwidth}
        \section{Model Architecture}
        \label{app:architecture}

    \centering
    \includegraphics[
        width=\textwidth,
        keepaspectratio
    ]{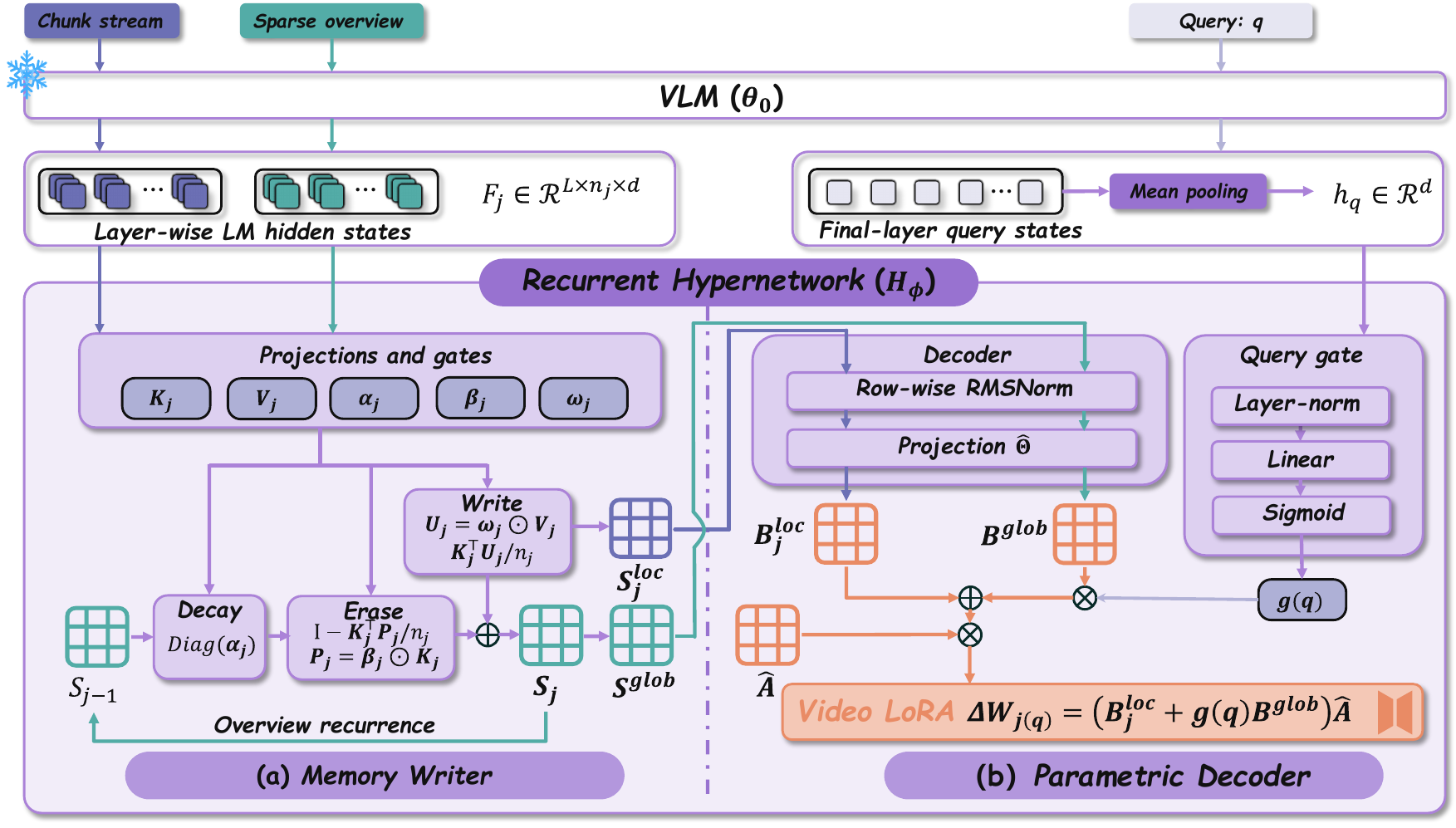}
    \captionsetup{hypcap=false}
    \captionof{figure}{Architecture of the recurrent hypernetwork $H_\phi$.
    The frozen VLM encodes each video chunk and sparse overview and returns layer-wise hidden states from its language model. A separate text-only forward pass mean-pools final-layer query-token states to obtain $\mathbf{h}_q$.
    (a) Memory writer. At each target LM layer, the writer processes the chunk and overview streams separately: the chunk-specific write term forms $\mathbf{S}_j^{\mathrm{loc}}$, while decay--erase--write updates accumulate the overview into $\mathbf{S}^{\mathrm{glob}}$.
    (b) Parameter decoder. The decoder row-normalizes and projects the local and global states with shared parameters, and the query gate scales only the global branch. Their combination produces $\Delta\mathbf{W}_j(q)$, which is injected into the MLP down-projection at that layer. Writer and decoder parameters are layer specific, while the query gate is shared across target layers.}
    \label{fig:method}
    \end{minipage}
    \vspace{0.4em}
}]
\raggedbottom

\subsection{Feature Extraction}
\label{app:features}
We use the frozen VLM itself as the feature extractor. Given a video chunk
$c_j$, the processor formats its frames as a multimodal input and the frozen
language model produces a sequence of hidden states at its intermediate
layers. Let $\mathcal{L}$ denote the target language-model layers and let
$n_j$ and $d$ be the resulting sequence length and hidden size. The extracted
feature tensor is
\begin{equation}
    \mathbf{F}_j
    = \operatorname{stack}_{\ell\in\mathcal{L}}
      \left(\mathbf{H}^{(\ell)}_j\right),
    \qquad
    \mathbf{H}^{(\ell)}_j\in\mathbb{R}^{n_j\times d},
\end{equation}
where $\mathbf{H}^{(\ell)}_j$ is the hidden-state sequence returned by the
VLM language model at layer $\ell$. We preserve the token order produced by
the VLM processor and retain the corresponding attention mask for padded
positions. Thus, the input to the memory writer is the stack of layer-wise
language-model hidden states $\mathbf{F}_j$, rather than the raw frames or a
separately trained visual encoder. The VLM parameters remain frozen during
feature extraction and throughout memory construction.

The query representation is extracted with a separate text-only forward
pass. We identify the token positions belonging to the query and mean-pool
their final-layer hidden states,
\begin{equation}
    \mathbf{h}_q
    = \frac{1}{|\mathcal{I}_q|}
      \sum_{t\in\mathcal{I}_q}
      \mathbf{H}^{(L)}_{q,t},
\end{equation}
where $\mathcal{I}_q$ is the set of query-token positions and $L$ is the
final language-model layer used for the query representation. The vector
$\mathbf{h}_q$ is passed to the query gate in the parameter decoder.

\subsection{Recurrent Memory Writer}
\label{app:writer}
For each target language-model layer, the memory writer receives the
corresponding slice of $\mathbf{F}_j$ and applies learned projections to
produce keys, values, and input-dependent gates. For a chunk with $n_j$ valid
tokens, the resulting tensors have shapes
\begin{equation}
    \mathbf{K}_j\in\mathbb{R}^{n_j\times r},\qquad
    \mathbf{V}_j\in\mathbb{R}^{n_j\times d_s},
\end{equation}
where $r$ is the LoRA rank and $d_s$ is the memory-state dimension. The erase and write gates modulate the token-level key and value projections within each chunk, while the decay gate controls the recurrent state. Token contributions are aggregated within the chunk, and the recurrent state is updated once per chunk according to Eq.~\mainequationref{eq:gdn2_memory_update}{3} of the main paper.
The decay gate $\boldsymbol{\alpha}_j$ is shared across the tokens in the
chunk, while the erase and write gates are token dependent. The factors
$1/n_j$ normalize the aggregate token contributions before the state update.

The two streams in Fig.~\ref{fig:method}(a) use the same writer design with
different inputs. For the local stream, the chunk-specific write term defined
in Eq.~\mainequationref{eq:local_memory_write}{6} of the main paper is cached for each candidate chunk. For
the global stream, we process a sparse uniform overview through the same
recurrence and retain its final state $\mathbf{S}^{\mathrm{glob}}$. Memory construction is query independent,
so the local states, global state, and original frame indices are built once
and reused for subsequent questions. Writer parameters are independent
across target language-model layers.

\noindent\textbf{Streaming execution.}
The writer update is causal in temporal order. A streaming video reader can
therefore produce the chunk-local write $\mathbf{S}^{\mathrm{loc}}_j$ and
advance the running global state $\mathbf{S}_j$ in the same pass, whose final
value is retained as $\mathbf{S}^{\mathrm{glob}}$. When a chunk contributes to
the sparse overview, its decoded frames and VLM hidden states can feed both
updates, avoiding a second traversal of the video and reducing
memory-construction overhead. The current implementation materializes the
two streams offline, while the recurrent formulation directly supports this
streaming schedule.

\subsection{Parameter Decoder}
\label{app:decoder}
The parameter decoder in Fig.~\ref{fig:method}(b) converts the cached local
and global states into a candidate-specific low-rank update. For each state,
it applies row-wise RMS normalization and a learned projection as described
by Eq.~\mainequationref{eq:memory_decoder}{4} of the main paper.
Within a target layer, the local and global branches share the decoder
parameters. The local state gives $\mathbf{B}^{\mathrm{loc}}_j$ and the global
state gives $\mathbf{B}^{\mathrm{glob}}$.

The query gate maps the pooled query representation $\mathbf{h}_q$ to a
scalar $g(q)$ and modulates only the global branch. Using the adapted decoder
parameters $\widehat{\mathbf{A}}$ and $\widehat{\mathbf{\Theta}}$, the
candidate update combines the local branch, the gated global branch, and the
shared low-rank factor in Eq.~\mainequationref{eq:retrieval_weight_update}{7} of the main paper.
The resulting update is injected into the MLP down-projection of the target
language-model layer only for query-dependent retrieval scoring. We compute
the query NLL under each candidate update and select the chunks with the
lowest scores. The selected original frames are then restored in temporal
order and passed to the frozen base VLM for final answering with $\theta_0$.
The retrieval update therefore supplies a question-conditioned relevance
signal, while the final answer is generated from the original visual
evidence. The query gate is shared across target layers, whereas the writer
and decoder parameters are layer specific.

\subsection{Backbone Configurations}
\label{app:backbone_configs}
We instantiate the same recurrent hypernetwork architecture for each
evaluated VLM backbone, adapting only the interface dimensions and target
language-model layers while keeping the VLM parameters frozen.

\section{Training Details}
\label{app:training}

\subsection{Memory Internalization}
\label{app:internalization}

\begin{table*}[!t]
\centering
\caption{Audited memory-internalization schedule for the evaluated backbones.
Counts are scheduled training samples in each stage.}
\label{tab:app_internalization_data}
\small
\setlength{\tabcolsep}{5pt}
\begin{tabular}{l l r r r r}
\toprule
Stage & Objective & Image samples & Video samples & Max. video frames & Steps \\
\midrule
Stage A & Image--text alignment & 892,480 & 41,792 & 30 & 14,598 \\
Stage B & Instruction tuning & 289,664 & 33,728 & 90 & 5,053 \\
Stage C & Long-video extension & 289,664 & 8,576 & 384 & 4,660 \\
\bottomrule
\end{tabular}
\end{table*}

\begin{figure*}[!t]
\centering
\includegraphics[width=\textwidth]{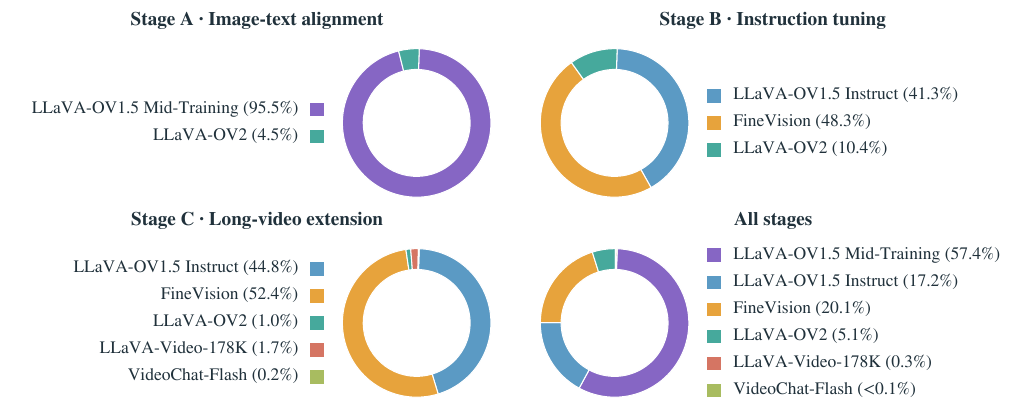}
\caption{Dataset-source proportions across training stages. Reused samples are counted once per stage.}
\label{fig:app_source_pies}
\end{figure*}

We train the memory writer and parameter decoder for each evaluated VLM
backbone while keeping that backbone frozen. Memory internalization follows a
three-stage curriculum that increases the temporal coverage of the video
supervision.

\noindent\textbf{Stage A: Image--text alignment.}
We first train the memory writer and decoder to map visual inputs to
language-supervised responses, establishing basic visual recognition and
captioning ability while the VLM backbone remains frozen. We use the
LLaVA-OneVision-1.5 Mid-Training image pool and LLaVA-OneVision-2 video
captions. \textbf{Sampling: 1 fps, at most 30 frames per video.}

\noindent\textbf{Stage B: Instruction tuning.}
We then train the memory modules to follow multimodal instructions and
produce task-conditioned responses. This stage uses the
LLaVA-OneVision-1.5 Instruct and FineVision image sources together with
LLaVA-OneVision-2 video data, while increasing the video frame cap to 90.
\textbf{Sampling: 1 fps, at most 90 frames per video.} The stage initializes
from the Stage A checkpoint.

\noindent\textbf{Stage C: Long-video extension.}
Finally, we extend the memory modules to longer videos and broader temporal
coverage while retaining the instruction-following behavior learned in Stage
B. We reuse the Stage B image-instruction pool and add longer video
supervision from LLaVA-OneVision-2, LLaVA-Video-178K, and VideoChat-Flash,
increasing the video frame cap to 384. \textbf{Sampling: 1 fps, at most 384
frames per video.} The stage initializes from the Stage B checkpoint. All
three stages optimize response-token cross-entropy with the VLM parameters
frozen.

\noindent\textbf{Optimization.} Each stage uses 8 NVIDIA A800 GPUs, a per-device batch
size of 1, gradient accumulation of 8, and an effective global batch size of
64. The learning rate is $10^{-4}$ in Stage A and $10^{-5}$ in Stages B and C.

The schedule contains 1,555,904 scheduled training samples. Image training
samples include single-image and multi-image instruction examples, while
video training samples contain one video with its associated supervision. The image-instruction pool
is reused in Stages B and C, so each scheduled use is counted in its stage.
Table~\ref{tab:app_internalization_data} summarizes the stage counts, video
frame caps, and optimizer steps, while Fig.~\ref{fig:app_source_pies} shows
the dataset-source composition for each stage and for all stages together.

\subsection{Retrieval Adaptation}
\label{app:adaptation}
Retrieval adaptation transforms the intermediate memory obtained during
memory internalization into retrieval-specific memory.

\noindent\textbf{Training data and supervision.}
We use GenS-Video-150K, which provides video--query pairs, sampled frames,
and frame-level relevance grades from 1 to 5. We group the released frames
in temporal order into chunks of up to 8 frames. For each query, a chunk
receives the maximum relevance
grade among its annotated frames. These chunk-level grades provide the
supervision for Eq.~\mainequationref{eq:retrieval_ranking_loss}{9} of the main paper. The retrieval query contains the
question and its answer options. We split the data by video and use 14,010
training videos.

\noindent\textbf{Decoder adaptation.}
We freeze the memory writer and train the decoder increments and query gate.

\noindent\textbf{Retrieval objective.}
We compute query NLL using Eq.~\mainequationref{eq:retrieval_nll}{8} and train with the objective in
Eq.~\mainequationref{eq:retrieval_training_loss}{10} of the main paper. The counterfactual term $\mathcal{L}_{\mathrm{cf}}$ compares the correct
global memory with another video's global memory while keeping the query
and local memories fixed. The positive term $\mathcal{L}_{\mathrm{pos}}$ compares the scores of chunks
with relevance grades of at least 4 against the frozen local-only readout,
using normalized relevance gains as weights. The anchor term $\mathcal{L}_{\mathrm{anchor}}$ regularizes
the decoder increments after normalization by the root-mean-square
magnitude of their original matrices.

\noindent\textbf{Optimization.}
We train for one epoch with AdamW on 8 NVIDIA A800 GPUs. Each GPU processes
one video and its associated queries per step, giving a global batch size
of 8 videos with gradient accumulation of 1. The query losses are averaged
across the batch. The learning rate is $5\times10^{-5}$ with a 3\% warm-up
and cosine decay, and the gradient norm is clipped at 1.0.
The ranking temperature is $\tau=0.1$. The loss weights are
$\lambda_{\mathrm{cf}}=0.25$, $\lambda_{\mathrm{pos}}=0.2$, and
$\lambda_{\mathrm{anchor}}=0.01$. The counterfactual and positive margins
are 0.02 and 0.05. The weight $\lambda_{\mathrm{cf}}$ increases linearly
over the first 10\% of training steps.

\section{Inference and Evaluation Details}
\label{app:evaluation}

\subsection{Frame Sampling and Memory Construction}
\label{app:sampling}
\noindent\textbf{Frame sampling.}
We sample frames at 2 fps, up to 2,048 per video. Following the chunk size
configured for memory internalization, we form 16-frame candidate chunks
at inference. The global overview is uniformly sampled from these
candidate frames and capped at 384 frames, matching the frame budget used
in the long-video extension stage.

\noindent\textbf{Memory construction.}
The frozen VLM and memory writer encode each candidate chunk into local
memory $\mathbf{S}^{\mathrm{loc}}_j$. The global overview is likewise
processed in 16-frame chunks using the same chunking configuration, and
the writer's final recurrent state forms $\mathbf{S}^{\mathrm{glob}}$.
We cache these states together with the original frame indices and reuse
them for queries on the same video.

\subsection{Retrieval and Answering}
\label{app:retrieval}
\noindent\textbf{Retrieval.}
The parameter decoder generates a query-conditioned update for each
candidate chunk using Eq.~\mainequationref{eq:retrieval_weight_update}{7} of the main paper. The scorer uses the same
prompt as retrieval adaptation: ``Describe the video segment in detail.''
We compute the mean NLL over the question and its answer options,
excluding prompt tokens, as in Eq.~\mainequationref{eq:retrieval_nll}{8}.
We select the four chunks with the lowest NLL.

\noindent\textbf{Answering.}
The four 16-frame chunks provide 64 original frames, matching the answering
budget in the main paper. We restore their temporal order and pass them
with the question and options to the frozen base VLM with parameters
$\theta_0$. We use the benchmark-specific prompts and scoring procedures
in VLMEvalKit, with thinking disabled for Qwen3.5.

\noindent\textbf{Answering prompts.}
Unless otherwise specified, we use the native prompts in VLMEvalKit.
For MLVU, we retain the native system prompt and request a single option
letter from Qwen3-VL.
For Qwen3.5, we adjust system prompts and, where needed, request only a
JSON object with the selected option letter in the \texttt{answer} field
(e.g., \texttt{\{"answer":"C"\}}).

\subsection{Video Library Retrieval}
\label{app:library}
Ultra-long videos and multi-video libraries require fast localization of
relevant content before answering. This motivates our video library
experiment, where the query does not specify which video contains the
evidence. We use a fixed library of 103 LVBench videos. The same hierarchy
can be applied to an ultra-long video by dividing it into contiguous
temporal sections and treating each section as a library entry.

We extend \method{} to this setting without additional training.
We cache local and global memories for each video, then rank videos by
query NLL under parameter updates decoded from their global memories
alone and retain the top-$K$ candidates, with $K=20$ in our experiment.
Within this shortlist, we score
each chunk using its local memory and its own video's query-gated global
memory, following Eqs.~\mainequationref{eq:retrieval_weight_update}{7} and \mainequationref{eq:retrieval_nll}{8} of the main paper. We pool the chunks
across shortlisted videos and select the four with the lowest NLL.
Their 64 original frames are grouped by video and ordered temporally
within each video for frozen VLM answering. The cached memories are
reused across queries.

\subsection{Efficiency Measurement}
\label{app:efficiency}
We measure repeated-query efficiency with Qwen3-VL-4B on five
duration-stratified LVBench videos and all their 76 questions. Each video
has one measured session per method on a single NVIDIA A800 (80GB). To make
the reuse pattern explicit, consider one video $v$ with $Q_v$ questions.
Once for this video, the session decodes the video, constructs its memory
bank, and exports the original-frame cache from 2,048 candidate frames.
For each of the $Q_v$ questions, \method{} encodes the query, scores the
candidate chunks with NLL, selects 64 frames, and runs the frozen VLM to
answer. Table~\ref{tab:app_efficiency_breakdown} specifies the timed
operations for each stage.

\begin{table}[H]
\centering
\caption{Measurement scope for the \method{} row in the main-paper
efficiency table (five LVBench videos, 76 questions).}
\label{tab:app_efficiency_breakdown}
\small
\setlength{\tabcolsep}{3pt}
\renewcommand{\arraystretch}{1.12}
\begin{tabularx}{\columnwidth}{@{}>{\raggedright\arraybackslash}p{0.22\columnwidth}
    >{\raggedright\arraybackslash}X r@{}}
\toprule
Stage & Timed operations & Time \\
\midrule
Preparation (Prep.) & Memory construction and original-frame cache export & 80.51 \\
Retrieval (Ret.) & Query encoding, extractor release, and NLL scoring & 1.26 \\
Answering (Ans.) & Frozen VLM answering from 64 selected frames & 3.17 \\
\midrule
Amortized (Amort.) & Total stage time amortized over questions & 9.82 \\
\bottomrule
\end{tabularx}
\par\smallskip
\begin{minipage}{\columnwidth}
\footnotesize
Preparation is in s/video; all other times are in s/query.
\end{minipage}
\end{table}

For video $v$, let $T_v^{\mathrm{prep}}$, $T_v^{\mathrm{ret}}$, and
$T_v^{\mathrm{ans}}$ denote the total preparation, retrieval, and answering
times, and let $Q_v$ be its number of questions. The amortized time is
$(T_v^{\mathrm{prep}}+T_v^{\mathrm{ret}}+T_v^{\mathrm{ans}})/Q_v$.
All entries average equally across videos, with retrieval and answering
times also divided by $Q_v$ before averaging.
Model loading, explicit warmups, and stage-external transitions are
excluded from the time columns.

The feature extractor, NLL scorer, and answering model run sequentially
and are released between stages. Peak GPU memory is the maximum PyTorch
allocated memory across model loading and all measured stages and videos;
explicit warmups are excluded. Fixed-input baselines reuse CPU video
preprocessing. KV reuse retains the video-prefix cache across questions,
while recomputation repeats visual encoding and prefilling.

\section{Additional Results and Analysis}
\label{app:additional_results}

\subsection{Additional Results}
\label{app:training_stage_ablation}
\noindent\textbf{Effect of Memory Internalization.} The main-paper ablation removes retrieval adaptation while retaining memory
internalization. We report
the complementary setting here: all memory-internalization stages are skipped,
and the writer, decoder, and query gate are trained jointly from random
initialization with the GenS ranking objective. This retrieval-only-from-scratch
recipe obtains 48.3\%, compared with 56.9\% for full \method{}, a gap of
8.6 percentage points. Retrieval
supervision alone therefore does not recover the visual-language initialization
provided by memory internalization.

For an external frame-selection reference, we also evaluate the official
GenS-trained Qwen2.5-VL-3B selector with the frozen Qwen3-VL-4B answerer. It
achieves 47.5\% under the same 2\,fps, 2,048-candidate-frame,
64-answer-frame budget and VLMEvalKit scoring protocol. This is an external
selector reference rather than a FastLVU ablation. The from-scratch run also
changes the trainable parameter scope: its writer is trainable, whereas the
standard retrieval-adaptation stage freezes the writer. Thus, the comparison
tests the complete two-stage recipe against retrieval-only training, rather
than isolating a single parameter change.

\begin{table}[H]
\centering
\caption{LVBench comparison of full \method{}, the setting without memory
internalization, and native GenS selection. All rows use Qwen3-VL-4B for
answering with 64 frames.}
\label{tab:app_training_stage_ablation}
\small
\setlength{\tabcolsep}{2.5pt}
\renewcommand{\arraystretch}{1.08}
\begin{tabularx}{0.72\columnwidth}{@{}>{\raggedright\arraybackslash}X r@{}}
\toprule
Setting & QA Acc. (\%) \\
\midrule
Full \method{} & 56.9 \\
w/o Memory Internalization & 48.3 \\
GenS-native & 47.5 \\
\bottomrule
\end{tabularx}
\end{table}

\subsection{Captioning and Question Answering from Memory}
\label{app:memory_generation}
\begin{figure*}[t]
\centering
\includegraphics[width=0.96\textwidth]{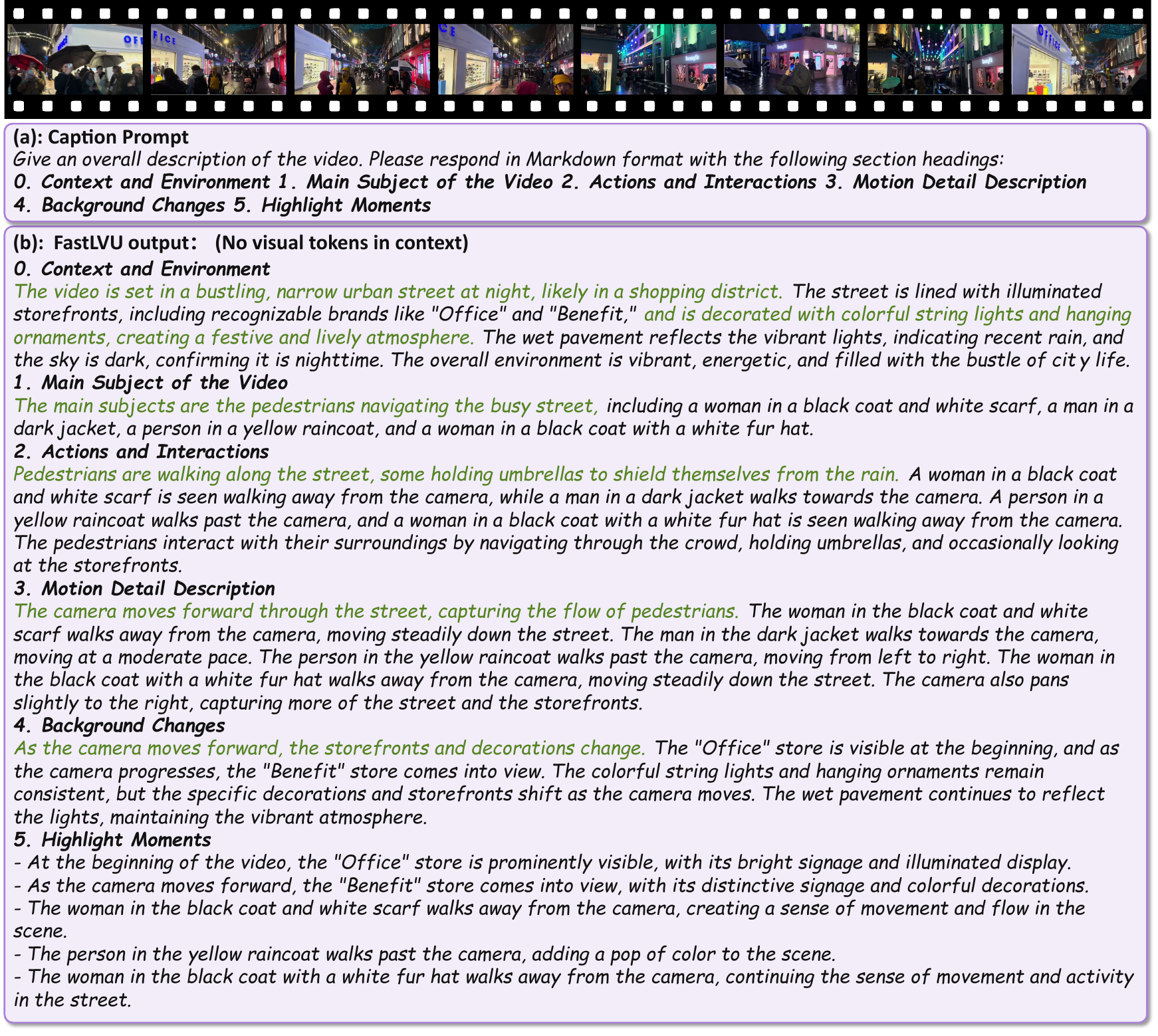}
\caption{Captioning from parametric memory after memory internalization,
without visual tokens in the answering context. Green highlights
indicate retained high-level scene and activity information.}
\label{fig:app_caption_sample1}
\end{figure*}

We first inspect the memory produced by memory internalization, before
retrieval adaptation, by asking it to caption two videos without reading back
the original frames. In the night-street example in
Fig.~\ref{fig:app_caption_sample1}, the caption captures the overall scene and
activity, including the busy street at night, pedestrians with umbrellas,
colorful lights, and forward camera motion. The green highlights illustrate
the high-level information retained in parametric memory.

\begin{figure*}[t]
\centering
\includegraphics[width=0.96\textwidth]{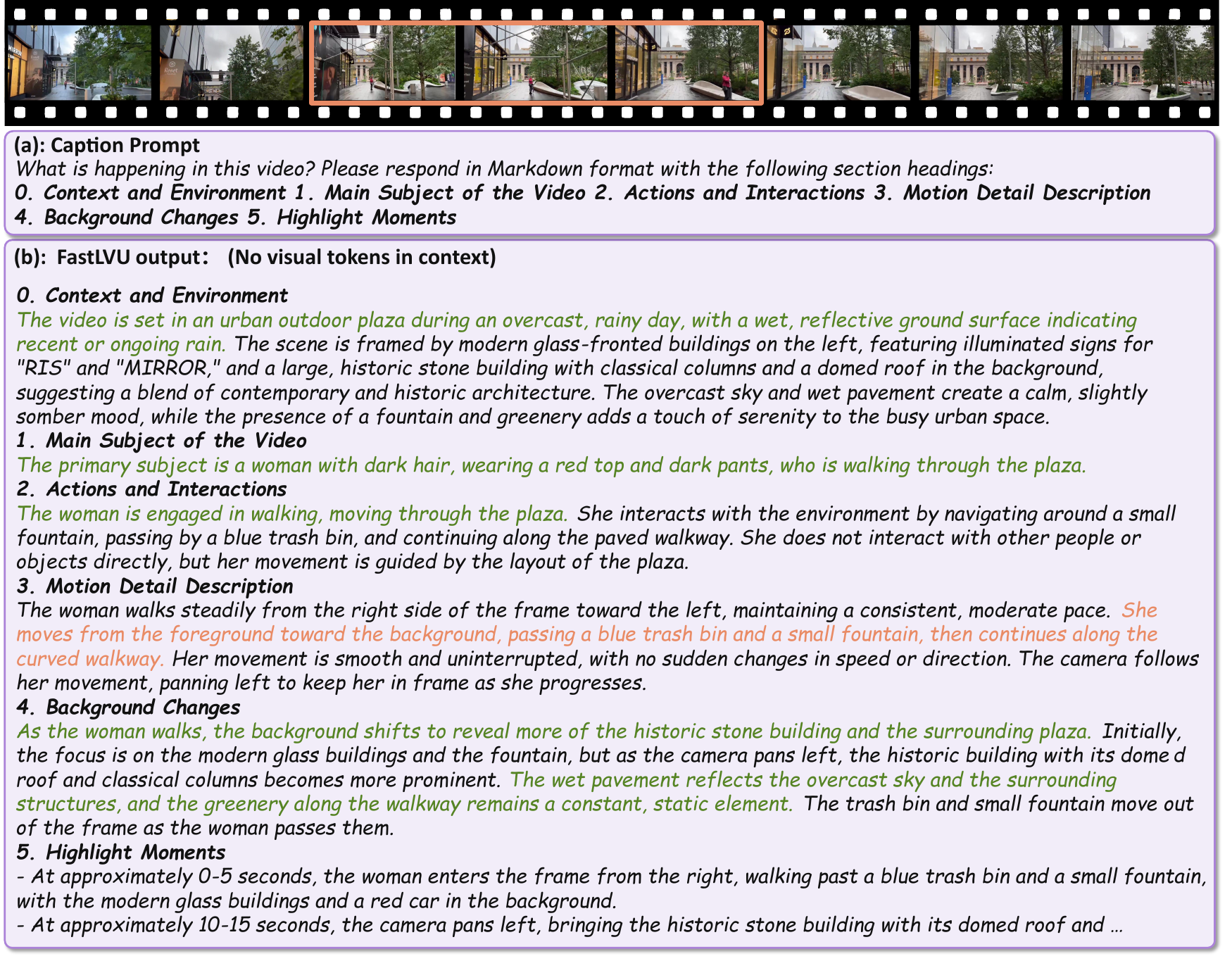}
\caption{Caption generated from the memory-internalization checkpoint for the
rainy-plaza example. Green text preserves the scene-level information, while
the orange text marks the incorrect foreground-to-background motion claim.}
\label{fig:app_caption_sample2}
\end{figure*}

The rainy-plaza example in Fig.~\ref{fig:app_caption_sample2} shows a concrete
temporal hallucination. The caption correctly identifies the plaza, the woman,
the fountain, the wet ground, and the historic building, but its orange claim
says that she moves from the foreground toward the background. The original
sequence shows the woman becoming larger as she approaches the camera around
8--16 seconds. Thus, the internalized memory provides a useful high-level
representation for locating relevant content, but it is not a reliable source
for exact motion direction or other fine details.

These examples motivate the division of labor in \method{}: query-conditioned
memory is used to rank candidate chunks from their high-level content, and the
selected original frames are then read by the frozen VLM to answer questions
that depend on fine visual details.

\subsection{Retrieval Examples and Analysis}
\label{app:retrieval_examples}
Fig.~\ref{fig:app_retrieval_failures} illustrates two failure modes with
Qwen3-VL-4B: incomplete event coverage and incorrect answering despite
retrieved evidence.

\noindent\textbf{Limited event coverage.}
In the MLVU counting example (top), the reference row shows key frames from
five distinct javelin-throw scenes. The four retrieved chunks cover the four
later scenes but miss the earliest one, marked 19\,s in the figure. Although
all retrieved chunks are relevant, their coverage is insufficient for the
full count: the model answers four instead of five. Increasing the number
of retrieved chunks may improve coverage for questions requiring evidence
from multiple events.

\noindent\textbf{Answering error after retrieval.}
In the LVBench tool-identification example (bottom), scissors are visible in
the actual selected frames, yet the frozen VLM answers ``Pen'' instead of
``Scissors.'' This case shows that retrieving relevant visual evidence does
not guarantee a correct answer; interpreting the selected evidence remains
a limitation of the answering model.

\clearpage

\clearpage

\clearpage
\begingroup
\makeatletter
\setlength{\@fptop}{0pt}
\setlength{\@dblfptop}{0pt}
\makeatother
\begin{figure*}[p]
\centering
\includegraphics[width=0.96\textwidth]{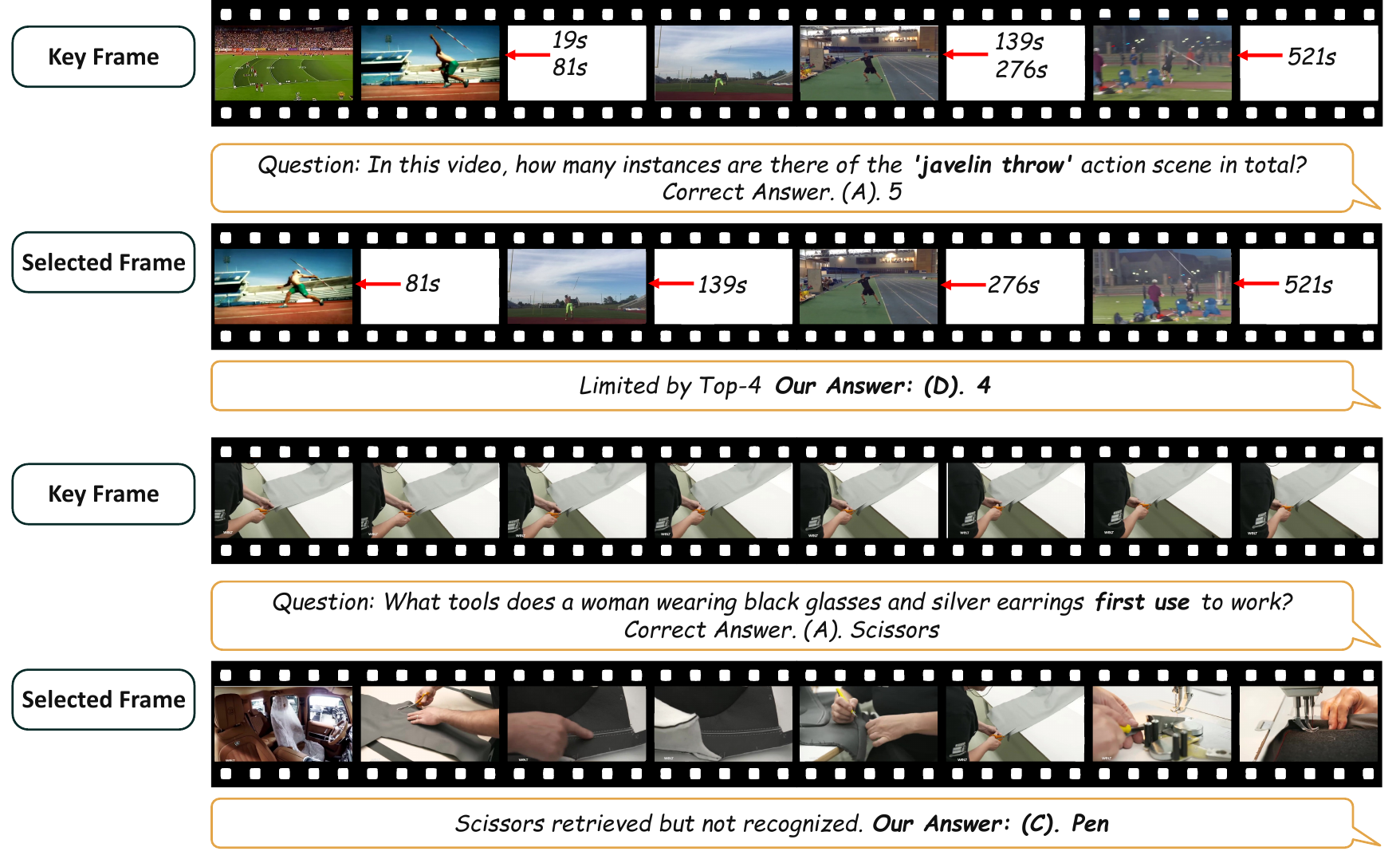}
\caption{Failure cases of \method{} with Qwen3-VL-4B.
\textbf{Top (MLVU):} The reference row shows five javelin-throw scenes.
Top-4 retrieves the four later scenes but misses the earliest one (19\,s),
and the model answers four instead of five.
\textbf{Bottom (LVBench):} Scissors appear in the selected frames, but the
answering model predicts ``Pen.'' Key frames are manually chosen reference
frames; selected frames are drawn from the actual answering inputs.}
\label{fig:app_retrieval_failures}
\end{figure*}
\clearpage
\endgroup

\stopcontents[supplementary]

\end{document}